\documentclass[letterpaper, 10pt, journal, twoside]{IEEEtran}
\usepackage[T1]{fontenc}
\usepackage{cite}
\usepackage{amsmath,amssymb}
\usepackage{graphicx}
\usepackage{booktabs}
\usepackage{xcolor}
\usepackage{tikz}
\usetikzlibrary{arrows.meta,positioning,fit,backgrounds,calc}
\usepackage[ruled,linesnumbered,noend]{algorithm2e}
\usepackage{microtype}
\usepackage[hidelinks]{hyperref}
\definecolor{rtc}{HTML}{257DE0}
\definecolor{bkc}{HTML}{00B894}
\newcommand{\sysname}{\mbox{OSM-VSLAM}}
\newcommand{\R}{\mathbf{R}}
\newcommand{\p}{\mathbf{p}}
\newcommand{\n}{\mathbf{n}}
\newcommand{\m}{\,\mathrm{m}}
\newcommand{\degs}{^\circ}
\SetAlFnt{\footnotesize}\SetAlCapFnt{\footnotesize}\SetAlCapNameFnt{\footnotesize}
\hypersetup{pdftitle={OSM-VSLAM: A General OpenStreetMap-Aided Framework for On-Road Stereo Visual SLAM}, pdfauthor={Lingtong Zhong, Guoqing Chen}}

\begin{document}
\title{\sysname{}: A General OpenStreetMap-Aided\\Framework for On-Road Stereo Visual SLAM}
\author{Lingtong Zhong and Guoqing Chen%
\thanks{(\emph{Corresponding author: Lingtong Zhong.})}%
\thanks{The authors are with Southeast University, Nanjing, China (e-mail: 230228946@seu.edu.cn).}%
}
\markboth{Preprint}{Zhong and Chen: \sysname{}: A General OpenStreetMap-Aided Framework for On-Road Stereo Visual SLAM}
\maketitle

\begin{abstract}
Stereo visual odometry drifts, and small errors in calibration and matching bias its scale. OpenStreetMap (OSM) could bound this drift, but its centerlines are imprecise, road widths are often missing, and long straight roads say nothing about the distance driven. We present \sysname{}, a general framework that aids on-road stereo visual SLAM with OSM and lets the map constrain only what it knows. It needs only relative poses from the odometry, so the stereo front-end can be exchanged. Instead of pulling the vehicle toward a centerline, the real-time layer uses the direction of the road, the chord between distant road points and a one-sided driving corridor, and estimates the odometry scale from the map. A separate on-road constraint gradually moves only the published pose back onto the road and leaves the estimator undisturbed. In parallel, a mapping layer repeatedly solves the whole drive so far, so that a later bend, loop or shape match also corrects the road behind it; a colored dense map follows every solution. The front-end is an improved SOFT2 in which a stereo offset estimated from far points replaces free extrinsics. In online runs on ten KITTI sequences, the average horizontal error falls from 4.99\,m (visual odometry) to 2.33\,m in real time and to 1.45\,m for the final map trajectory, and the share of frames outside the OSM corridors from 36.5 to 0.7\,\%. With the same parameters, the framework lowers the error of ORB-SLAM3 odometry from 8.55 to 3.53\,m. Loops and a height chain reduce the mismatch between two passes of a place from 1.40 to 0.41\,m in the plane and from 4.63 to 0.03\,m in height.
\end{abstract}

\begin{figure}[t]
\centering
\includegraphics[width=\columnwidth]{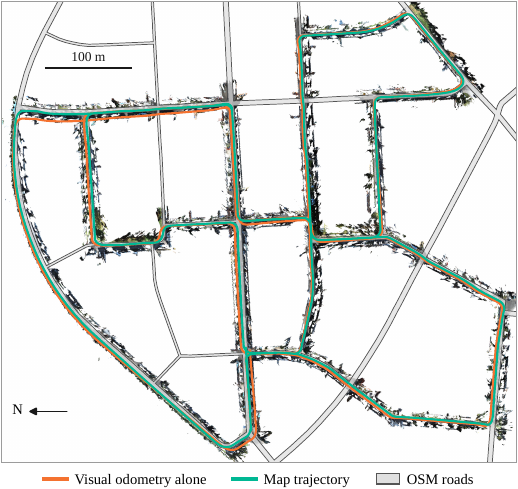}
\caption{Final dense map of KITTI sequence 00 from above, with the OSM roads drawn over it at the width of our road model. The odometry of the stereo front-end alone has an RMSE of 5.49\,m and runs beside the roads in many places. The map trajectory, with loops, reaches 1.99\,m and stays on them almost everywhere. The dense map is built on the map trajectory.}
\label{fig:teaser}
\end{figure}

\section{Introduction}
\IEEEPARstart{S}{tereo} cameras are a cheap way to measure the motion of a road vehicle, and stereo visual odometry (VO) has become accurate to about one percent of the distance driven \cite{scaramuzza2011,soft2,stereodso}. After a few kilometers, however, one percent means tens of meters; in Fig.~\ref{fig:teaser}, long parts of the odometry trajectory lie beside the road. Part of this error is random. Another part is systematic: small errors in the calibration and in the matches bias the scale of the trajectory \cite{kittical,dubbelman2009}, and the images of a single drive reveal this only in part. Loop closure removes drift where a place is seen again \cite{orbslam2,orbslam3}, but most drives revisit few places, and a loop comes too late for the pose that was needed when the vehicle first passed.

A road vehicle has another source of information: it drives on roads, and the roads are mapped. OpenStreetMap (OSM) \cite{haklay2008} is free, covers most of the drivable network, and takes little storage. High-definition maps are more precise but costly to build and to keep up to date \cite{bao2023}. Correcting odometry with a road network is an old idea \cite{quddus2007,newson2009} that has often been applied to visual odometry \cite{brubaker2013lost,floros2013,parra2012,xu2023,caballero}. Three properties of the map make it harder than it looks:
\begin{itemize}
\item \emph{The map is imprecise across the road.} A way in OSM is a polyline somewhere on the carriageway. Its offset from the true center can reach several meters \cite{haklay2010}, and most ways carry no width. The vehicle, in turn, does not drive on the centerline. Snapping the pose to this line merely replaces the drift with the error of the map.
\item \emph{The map is silent along the road.} On a straight road, the position along the road is not observable. A scale error of 0.5\,\% grows to 10\,m on a 2\,km stretch of highway, and no road constraint notices it before the next bend.
\item \emph{The association can be wrong.} Parallel carriageways, ramps and junctions offer several roads within a few meters, and a strong constraint to the wrong road is worse than none.
\end{itemize}

\begin{figure*}[t]
\centering
\begin{tikzpicture}[
  font=\footnotesize, >={Stealth[length=1.6mm]},
  box/.style={draw=black!55, line width=0.4pt, rounded corners=1.2pt, align=center, inner sep=2.6pt, minimum height=7.2mm, fill=white},
  inp/.style={box, fill=black!5}, outp/.style={box, line width=0.8pt},
  lay/.style={rounded corners=2.5pt, line width=0.5pt}, flow/.style={->, line width=0.5pt, draw=black!75}, map/.style={->, line width=0.5pt, draw=black!75, densely dashed}]
\node[inp, text width=20mm] (cam) at (0,0) {Stereo images};
\node[inp, text width=20mm] (osm) at (0,-2.55) {OSM roads};
\node[box, text width=20mm] (vo) at (2.95,0) {Stereo VO\\front-end};
\node[box, text width=25mm] (road) at (2.95,-2.55) {Road model:\\driving corridors};
\node[box, text width=30mm] (win) at (6.65,0) {Sliding-window graph:\\odometry, direction,\\chord, corridor factors};
\node[box, text width=23mm] (sc) at (6.0,-1.52) {Scale filter};
\node[box, text width=23mm] (rel) at (8.75,-1.52) {Shape matching\\re-localization};
\node[box, text width=22mm] (trk) at (10.15,0) {Rate-limited\\correction};
\node[box, text width=22mm] (con) at (12.95,0) {On-road\\constraint};
\node[outp, text width=21mm, draw=rtc] (rt) at (15.65,0) {Real-time\\pose};
\node[box, text width=23mm] (loop) at (6.0,-3.85) {Stereo loop\\closures};
\node[box, text width=30mm] (be) at (9.6,-3.85) {Batch graph:\\all poses so far,\\piecewise-linear scale};
\node[box, text width=19mm] (hc) at (12.95,-3.85) {Height chain};
\node[outp, text width=21mm, draw=bkc] (mp) at (15.65,-3.85) {Map\\trajectory};
\node[box, text width=38mm] (fu) at (8.2,-5.3) {Dense fusion around the vehicle,\\along the local odometry};
\node[box, text width=22mm] (pt) at (12.95,-5.3) {Points attached\\to their frames};
\node[outp, text width=21mm, draw=bkc] (dm) at (15.65,-5.3) {Dense map};
\begin{scope}[on background layer]
\node[lay, draw=rtc, fill=rtc!6, fit=(win)(sc)(rel)(trk)(con), inner xsep=5pt, inner ysep=6pt] (L1) {};
\node[lay, draw=bkc, fill=bkc!7, fit=(loop)(be)(hc)(fu)(pt), inner xsep=5pt, inner ysep=6pt] (L2) {};
\end{scope}
\node[anchor=south west, font=\footnotesize\itshape, inner sep=1.5pt] at ([yshift=0.5pt]L1.north west) {Localization, every frame};
\node[anchor=north west, font=\footnotesize\itshape, inner sep=1.5pt] at ([yshift=-1pt]L2.south west) {Mapping, in parallel};
\draw[flow] (cam) -- (vo); \draw[flow] (osm) -- (road);
\draw[flow] (vo) -- (win); \draw[flow] (win) -- (trk); \draw[flow] (trk) -- (con); \draw[flow] (con) -- (rt);
\draw[<->, line width=0.5pt, draw=black!75] (sc.north) -- (sc.north |- win.south); \draw[<->, line width=0.5pt, draw=black!75] ([xshift=-6mm]rel.north) -- ([xshift=-6mm]rel.north |- win.south);
\coordinate (j) at (4.42,-2.55);
\draw[line width=0.5pt, draw=black!75, densely dashed] (road.east) -- (j);
\draw[map] (j) |- ([yshift=-2.6mm]win.west);
\draw[map] (j) -| (con.south);
\draw[map] (10.35,-2.55) -- (10.35,-3.5 |- be.north);
\draw[flow] (8.75,0 |- L1.south) -- (8.75,0 |- be.north);
\draw[flow] (loop) -- (be); \draw[flow] (be) -- (hc); \draw[flow] (hc) -- (mp);
\draw[flow] (cam.west) -- ++(-2.2mm,0) |- (loop.west); \draw[flow] ([xshift=-2.2mm]cam.west |- loop.west) |- (fu.west);
\draw[flow] (fu) -- (pt); \draw[flow] (hc) -- (pt); \draw[flow] (pt) -- (dm);
\end{tikzpicture}
\caption{Overview of \sysname{}. Solid arrows carry image and pose data, dashed arrows the OSM road model. The stereo front-end can be exchanged. The localization layer (blue) is causal and outputs one pose per stereo pair. The mapping layer (green) runs in parallel: its batch graph repeatedly solves for all frames so far, and the points of the dense map move with their frames. Its result is not fed back to the real-time pose.}
\label{fig:overview}
\end{figure*}
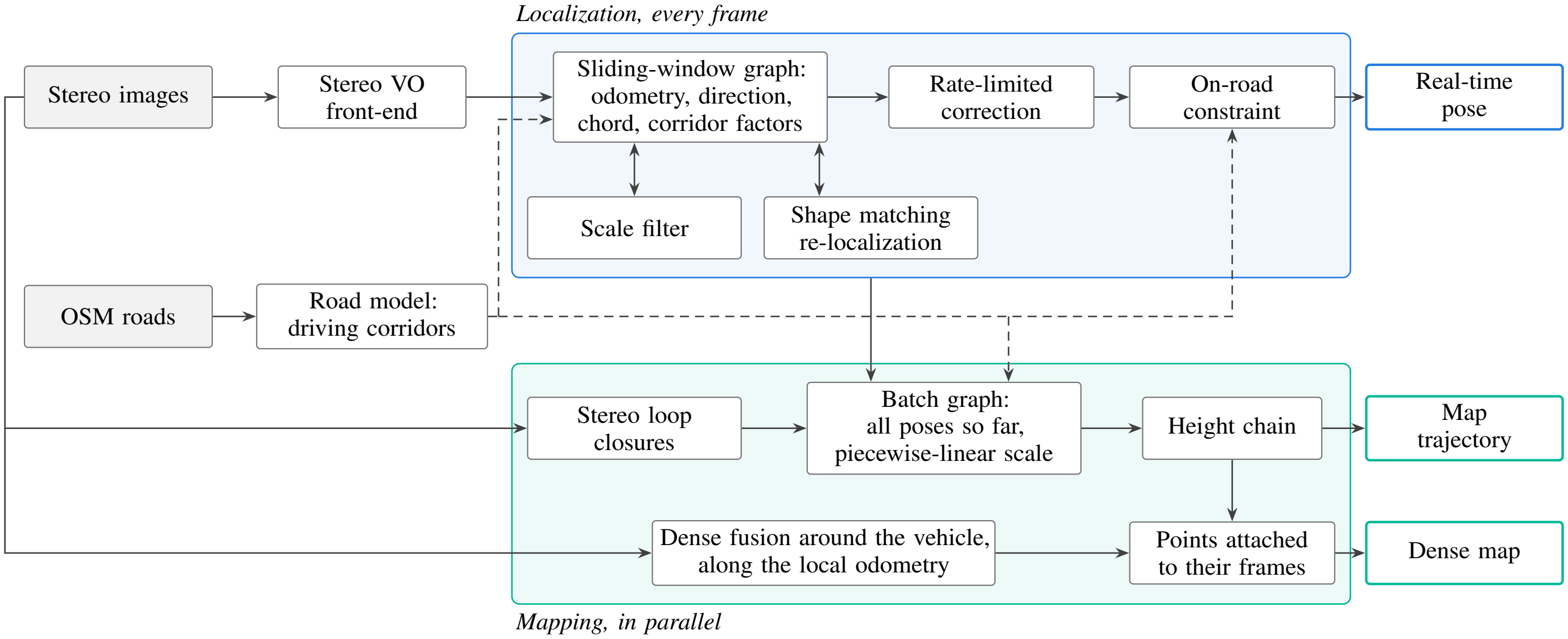

Existing methods mostly align the trajectory with the road lines of the map \cite{tomodometry,mpf,caballero}. We follow a different rule: \emph{the map may constrain only what it knows, and each output uses all the information available at its own time.} This leads to \sysname{}, a framework with two layers (Fig.~\ref{fig:overview}). The localization layer is causal and publishes a pose for every stereo pair. It uses the map through directions, chords and one-sided corridors, none of which depends on where the vehicle drives within its side of the road. The mapping layer runs in parallel and may revise the past. It repeatedly solves the entire drive so far: once a bend reveals the scale of the highway before it, that highway is corrected, and the dense map moves along. Both layers need only relative poses from the odometry. This makes the framework general: the stereo front-end can be exchanged, and only its expected scale error has to be set. We show this with three front-ends, ORB-SLAM3 among them (Section~\ref{sec:pub}).

The contributions of this paper are:
\begin{enumerate}
\item \emph{Localization with only what the map knows.} Direction, chord and one-sided corridor factors take the course of the road from OSM and leave the lateral position free, so the error of the centerline is not copied into the pose. The map also serves to estimate the odometry scale, and a carriageway-aware association keeps the factors available on divided highways (Section~\ref{sec:loc}).
\item \emph{An on-road constraint on the output, not on the estimator.} It tracks the road through ramps and forks and shifts only the published pose, gradually, back into the corridor. It lowers the share of frames outside the corridors from 10.2 to 0.7\,\% without a loss of accuracy, whereas a hard corridor inside the solver degrades the estimate on the highway (Sections~\ref{sec:onroad} and~\ref{sec:abl}).
\item \emph{Mapping that corrects the past during the drive.} The second layer repeatedly solves the entire drive with information that the real-time poses did not have: map fixes turned into anchors, roads tracked through ramps, stereo loop closures whose candidates come from the map-aided position instead of an appearance database, and a height chain that merges the double layers of revisited roads. The dense map follows every solution without fusing an image again (Section~\ref{sec:map}).
\item \emph{A more accurate stereo front-end.} Three changes to SOFT2 \cite{soft2} lower the translation error of our implementation from 1.02 to 0.72\,\%: a disparity offset estimated from far points replaces extrinsics that are free in every frame, one narrow robust kernel serves all motion estimates, and the principal point is measured in turns (Section~\ref{sec:fe}).
\end{enumerate}
The first three form the general framework; the fourth is the front-end that we use with it. \sysname{} is evaluated in online runs on ten KITTI sequences.

\section{Related Work}
\subsection{Visual Odometry and SLAM for Road Vehicles}
Feature-based \cite{orbslam2,orbslam3} and direct \cite{stereodso} stereo systems reach translation errors of about 1\,\% on KITTI \cite{kitti2012}. SOFT2 \cite{soft2} is among the most accurate; it uses a point-to-epipolar-line metric and refines the stereo extrinsics online. Its authors also showed that the KITTI calibration itself limits the accuracy \cite{kittical}. A stereo rig can be calibrated continuously while it moves \cite{dang2009,teso}, and a camera that rotates reveals its intrinsic parameters \cite{hartley1997}. We use both facts, but only for the few parameters that a drive determines reliably. Scale drift is well known in monocular SLAM, where it is corrected at loop closure \cite{strasdat2010}. In stereo, the remaining scale error is smaller, but on a road without loops it dominates the along-track error. We therefore treat the VO scale as a state that the map can observe.

Other systems exploit the road surface. RC-SLAM \cite{rcslam} estimates local road planes from stereo images and optimizes them jointly with the poses and the map points, since a vehicle stays in contact with the ground. This reduces the vertical drift without a prior map. However, the planes do not tell where the road leads, and accumulated horizontal drift is corrected only at loops. \sysname{} instead uses the course of the road in a global map, which limits the horizontal drift without any revisit. Its constraints act on the poses of a given odometry rather than inside a particular bundle adjustment, so they can be combined with different front-ends.

\subsection{Localization on Road Networks}
Brubaker et al. \cite{brubaker2013lost,brubaker2016map} localize a vehicle on OSM from visual odometry alone, with a probabilistic model over road segments, and report an average error of about 3\,m. Floros et al. \cite{floros2013} match the trajectory shape to the map with chamfer matching inside a particle filter. Other work matches odometry to road graphs by heading and length sequences \cite{cheng2021}, by snapping \cite{osnap}, or by probabilistic matching on drivable maps \cite{merriaux2015,parra2012}. These methods aim at global localization; their output is a position on the network, not a consistent trajectory for mapping.

A second group corrects the drift of a given odometry. TOM-Odometry \cite{tomodometry} and MPF \cite{mpf} align the trajectory with a topological map. Xu et al. \cite{xu2023} add road-network constraints to a pose graph, and Liu et al. \cite{liu2026map} use a map in a visual SLAM factor graph. Caballero et al. \cite{caballero} register short trajectory segments to OSM lane centerlines with a trimmed ICP, independently of the odometry source. Tan and Meghjani \cite{tan2024} use street maps to track a vehicle in rain. \sysname{} also corrects a given odometry, but it differs in three ways. First, most of these methods pull the trajectory toward a centerline, whereas we take only the direction from it and leave the lateral position free as long as the vehicle is on its side of the road. Second, a separate constraint on the output keeps the published pose on the road without acting on the estimate. Third, the framework does not end with the real-time pose: a second layer revises the past trajectory and a dense map with everything that is observed later.

\subsection{OSM in SLAM}
Buildings from OSM have served as landmarks or priors for LiDAR \cite{vysotska2017,frosi2023,cho2022,kurda2025,kulmer2025}, as have semantic descriptors \cite{yan2019} and road surfaces \cite{ruchti2015,suger2017,maplite}. OSM-SLAM \cite{frosi2023}, for example, aligns OSM buildings with the scans in a LiDAR SLAM. With cameras, intersections have been detected and matched \cite{ballardini2019}, MOSM-SLAM \cite{mosmslam} associates geometric structure with OSM in a monocular system, and learned methods localize images directly in 2-D maps \cite{orienternet,maplocnet,zhou2021}. \sysname{} needs neither a learned model nor building data. Its inputs are stereo images and the road graph, and its outputs include a dense map that stays consistent when a road is revisited.

\section{Preliminaries}
\subsection{Frames and Notation}\label{sec:frames}
The map frame is a local frame with $x$, $y$ in the horizontal plane and $z$ up. OSM coordinates are projected into it with the spherical Mercator projection that KITTI uses for its reference. In the units of this projection, one meter on the ground measures 0.998 to the east and 1.001 to the north at the latitude of the recordings, and the steps of the front-end are converted accordingly. Frame $k$ has the horizontal pose $\mathbf{x}_k=(\p_k,\psi_k)\in\mathrm{SE}(2)$. The VO front-end provides six-degree-of-freedom poses; between frames $k-1$ and $k$ we take from them the planar translation $\mathbf{t}_k\in\mathbb{R}^2$ in the vehicle frame and the heading change $\delta_k$. Roll, pitch and height are those of the front-end unless stated otherwise. $\ell_k$ is the path length up to frame $k$, $[a]_+=\max(a,0)$, and $\angle\mathbf{v}$ is the direction of a vector $\mathbf{v}$. The first pose is given (in our experiments by the reference, in a vehicle by GNSS).

\subsection{Road Model from OSM}\label{sec:road}
We keep the drivable road classes and sample every way at intervals of 1\,m. Each sample has a position $\mathbf{c}$, a direction $\theta$ and a normal $\n$ that points to the left of the travel direction. The carriageway width $W$ comes from the \texttt{width} tag if present, else from the number of lanes, else from a default for the road class.

\begin{figure}[t]
\centering
\begin{tikzpicture}[font=\scriptsize, >={Stealth[length=1.4mm]}, x=1mm, y=1mm,
  cl/.style={black!55, line width=0.5pt, dash pattern=on 2pt off 1.2pt}, corr/.style={fill=black!9, draw=none}, dim/.style={<->, line width=0.4pt, black!70},
  pose/.style={circle, fill=rtc, inner sep=0pt, minimum size=1.5mm}, veh/.style={->, line width=0.9pt, rtc}, ttl/.style={anchor=west, inner sep=0pt}]
\begin{scope}
\node[ttl] at (0,24) {(a) Driving corridor};
\fill[corr] (0,6) rectangle (9,21); \draw[black!45, line width=0.4pt] (0,6) -- (0,21) (9,6) -- (9,21);
\draw[cl] (4.5,6) -- (4.5,21); \draw[veh] (4.5,9) -- (4.5,16);
\draw[dim] (0,4.6) -- node[below, inner sep=1.2pt] {$W$} (9,4.6);
\node at (4.5,-0.6) {one-way};
\fill[corr] (20,6) rectangle (26,21); \draw[black!45, line width=0.4pt] (14,6) -- (14,21) (26,6) -- (26,21);
\draw[cl] (20,6) -- (20,21); \draw[veh] (23,9) -- (23,16); \draw[->, line width=0.6pt, black!45] (17,17) -- (17,10);
\draw[dim] (20,4.6) -- node[below, inner sep=1.2pt] {$W/2$} (26,4.6);
\node at (20,-0.6) {wide two-way};
\end{scope}
\begin{scope}[xshift=30.5mm]
\node[ttl] at (0,24) {(b) Direction, chord};
\draw[cl] (0,3) .. controls (9,3.6) and (19,6.6) .. (28,13);
\foreach \x/\y [count=\i] in {0/8.0, 6/8.8, 12/10.6, 17/12.9, 22/15.9, 27/19.6} {\node[pose] (p\i) at (\x,\y) {};}
\draw[rtc, line width=0.5pt] (p1) -- (p2) -- (p3) -- (p4) -- (p5) -- (p6);
\draw[bkc, line width=0.9pt, ->] (p1) -- (p6);
\draw[bkc, line width=0.9pt, ->] (0,3) -- (28,13);
\node[bkc!60!black, inner sep=0.5pt, rotate=19.7] at (13.5,4.9) {};
\node[bkc!60!black, anchor=north west, inner sep=0.5pt] at (15,4.6) {road chord};
\node[bkc!60!black, anchor=south east, inner sep=0.5pt] at (15.2,15.2) {$\mathbf p_b-\mathbf p_a$};
\end{scope}
\begin{scope}[xshift=62mm]
\node[ttl] at (0,24) {(c) Tracked road};
\fill[corr] (0,8) .. controls (8,8) and (12.4,12) .. (13,21) -- (20,21) .. controls (19,7) and (11,1) .. (0,1) -- cycle;
\draw[cl] (0,4.5) .. controls (10,4.5) and (15.6,9.5) .. (16.5,21);
\draw[rtc!55, line width=1pt] (0,5.6) .. controls (4,6.4) and (6,9.6) .. (7.4,13) .. controls (8.4,15.5) and (9,18) .. (9.6,21);
\draw[rtc, line width=1pt] (0,5.6) .. controls (4.2,6) and (6.8,8.8) .. (8.9,11.1) .. controls (11.3,13.8) and (12.6,17) .. (13,21);
\draw[->, line width=0.45pt, black!80] (7.4,13) -- (9.9,12.1);
\draw[->, line width=0.45pt, black!80] (8.9,17.6) -- (12.3,17);
\end{scope}
\end{tikzpicture}
\caption{Use of the map. (a) The driving corridor (gray) of one-way and of wide two-way roads. (b) The direction factor compares the direction of motion with that of the road; the chord factor compares the vector between two poses with the vector between their matched road points (green). Neither depends on the lateral position. (c) The on-road constraint moves a published pose (light blue) sideways into the corridor of the tracked road (blue).}
\label{fig:factors}
\end{figure}
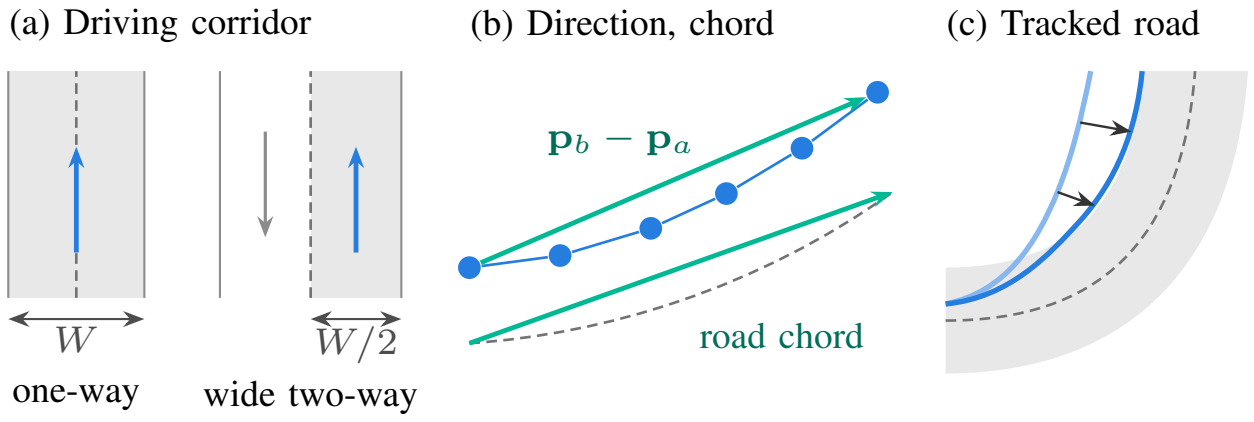

The \emph{driving corridor} is the interval of lateral offsets $d=\n^\top(\p-\mathbf{c})$ in which a vehicle may drive (Fig.~\ref{fig:factors}a):
\begin{equation}
[d_{\min},d_{\max}]=
\begin{cases}
[-\tfrac{W}{2},0] & \text{two-way major, } W\ge 6.5\m,\\
[-\tfrac{W}{2},\tfrac{W}{2}] & \text{otherwise.}
\end{cases}
\label{eq:corridor}
\end{equation}
The first case is the driving side for right-hand traffic. Narrow residential streets are driven in the middle, so their whole width is allowed. A way matches a pose only if its direction is within $30\degs$ of the direction of motion; one-way streets match only in their travel direction. A sample is \emph{straight} if the way turns by less than $3\degs$ within $\pm15\m$.

\section{Stereo Front-End: An Improved SOFT2}\label{sec:fe}
The front-end follows SOFT2 \cite{soft2}. The baseline (\emph{base}) is our implementation of SOFT2 from its published description. The \emph{improved} front-end changes three parts of it and is the front-end of \sysname{} in all experiments unless stated otherwise. It does not use the map.

\subsection{Baseline: SOFT2 Re-Implemented}\label{sec:base}
Image patches are matched between two consecutive stereo pairs, guided by a predicted motion and with one hypothesis for upright surfaces and one for the ground. The matches in the left images give the rotation $\R$ and the unit direction of travel $\mathbf{d}$ by minimizing distances to epipolar lines. The matches across the cameras then give the step length, jointly with a small rotation that corrects the stereo extrinsics in every frame. An adjustment over three frames refines the result. This is the structure of SOFT2. Our motion prediction, selection of features and matches, priors and loss functions differ in detail, and the baseline does not reach the published accuracy. We therefore list the published values next to ours (Section~\ref{sec:fevers}). On KITTI, the trajectories of the baseline are 0.4 to 2.1\,\% too short.

\subsection{Stereo Offset from Far Points}\label{sec:offset}
We trace this shortening to the matches: the disparities of near points disagree with their motion between frames by 0.1 to 0.4\,px. The disagreement is systematic and depends on the scene. Extrinsics that are free in every frame absorb this disagreement as a small yaw between the cameras. Such a yaw changes all disparities by nearly the same amount, and an offset $\epsilon$ of a disparity $\eta$ changes the step length that the point implies by the fraction $\epsilon/\eta$.

We therefore keep the calibrated extrinsics and estimate only a constant offset $\epsilon$, from points that say little about the step length. Let $\mathbf{r}$ be the ray of a point in the current left image, $\eta$ its disparity, $f$ the focal length, $B$ the baseline and $(\R,\mathbf{t})$ the metric motion from the current to the previous frame. The point should appear in the previous left image at
\begin{equation}
\hat{\mathbf{u}}(\epsilon)=\pi\!\left(\R\,\mathbf{r}+\frac{\eta+\epsilon}{fB}\,\mathbf{t}\right),
\label{eq:offset}
\end{equation}
where $\pi$ is the projection. The offset moves every point by about $\epsilon\,\|\mathbf{t}_\perp\|/B$, whatever its depth, where $\mathbf{t}_\perp$ is the component of $\mathbf{t}$ perpendicular to the ray. A wrong step length, in contrast, moves a point in proportion to its parallax between the frames. Points with less than 6\,px of parallax therefore reveal the offset but hardly the step length.

In every frame, the near points (more than 8\,px) first give a correction of $\mathbf{t}$ that is used only inside this estimate, and the far points then give $\epsilon$. Vehicles that travel along with the camera also have little parallax. They imply an offset of $-\eta$ and are removed by Tukey's biweight with a width of four standard deviations. The estimate has a memory of 200 frames and is applied from the next frame on. It is not updated when the vehicle is slow (steps below 0.6\,m), when it turns (more than $0.5\degs$ per frame), or when the near points do not move like one static scene.

Two checks complete this part. The pitch between the cameras, which $\epsilon$ cannot express, is monitored and estimated online once it exceeds $0.1\degs$; on KITTI, it stays below this threshold. If the step length changes by more than 0.15\,m from one frame to the next, the previous motion is kept.

\subsection{One Narrow Robust Kernel}\label{sec:kernel}
The matches that pass RANSAC still contain errors of a few tenths of a pixel, caused by slowly moving objects, occlusion edges, or patches on the wrong plane. These errors exceed the noise of a good match, about 0.1\,px, but stay below the RANSAC threshold of 1\,px, so least squares gives them full weight. We therefore refine the least-squares motion by minimizing
\begin{equation}
\sum_i\log\!\left(1+r_i(\R,\mathbf{d})^2/\kappa^2\right),\qquad \kappa=0.15\,\mathrm{px},
\label{eq:kernel}
\end{equation}
where $r_i$ is the Sampson distance of match $i$ in pixels. The same kernel replaces a Huber loss of 1\,px in the three-frame adjustment and in the estimate of the step length, where each match receives a single weight from its distances in all camera pairs.

With a kernel this narrow, the cost can have two minima, one of them supported by the matches on moving objects. Since a vehicle moves smoothly, we start the minimization both from the least-squares motion and from the motion of the previous frame, and keep the solution with the lower cost.

\subsection{Principal Point from Turns}\label{sec:pp}
An error $e$ of the principal point in the image column turns the estimated direction of travel by $e/f$. A camera that only translates cannot detect this error, but a rotating camera can \cite{hartley1997}. A yaw step $\omega$ causes a horizontal flow $f(1+x^2)\,\omega$ at the normalized coordinate $x$, centered at the true principal point, so the error leaves a residual flow of $(2xe\,\omega,\;ye\,\omega)$. An error in the image row tilts the camera by $e/f$, and a turn by the angle $\alpha$ then seems to come with a roll of $\alpha e/f$. For 4\,px and a right-angle turn this is $0.5\degs$.

The signal is weak, because the estimated motion absorbs most of it. In a simulated street with the KITTI camera, an error of 4\,px in the column leaves epipolar residuals of 0.02\,px near the image border at $3\degs$ per frame, and an error in the row still less. We therefore evaluate only complete turns, of at least $20\degs$ with at least $1\degs$ per frame. The focal length, one radial distortion parameter and the motions of all frames of the turn are estimated together with the principal point and then eliminated. Turn $j$ then yields one measurement $z_j$ per image axis with the formal variance $v_j$. The systematic errors of the matches differ from turn to turn, and part of them changes sign with the turning direction $\tau_j=\pm1$. We model both:
\begin{equation}
z_j=c+\tau_j\,g+n_j,\qquad n_j\sim\mathcal{N}\!\left(0,\;v_j+(1.5\,\mathrm{px})^2\right).
\label{eq:pp}
\end{equation}
A Kalman filter over the turns estimates the error $c$ of the principal point and the direction-dependent error $g$, both starting at $0\pm3$\,px in every drive, with innovations clipped at two standard deviations. The correction $c$ is used from the next frame on.

\section{Real-Time Localization}\label{sec:loc}
The localizer takes from the map where a road leads and on which side of it one drives, but not where exactly the vehicle is on it.

\subsection{Sliding-Window Graph}
The localizer estimates the poses of the last 800 frames by minimizing
\begin{equation}
\sum_k\|\mathbf{r}^{o}_k\|^2_{\Sigma_k}+\sum_{k}\rho(r^{d}_k)+\sum_{(a,b)}\rho(r^{c}_{ab})+\sum_{k}\rho(r^{l}_k)+\|\mathbf{r}^{p}\|^2,
\label{eq:cost}
\end{equation}
where $\rho$ is the Cauchy kernel with a scale of two standard deviations and $\mathbf{r}^p$ fixes the oldest pose. The graph is solved every ten frames with three Gauss--Newton iterations \cite{dellaert2017} and iteratively reweighted least squares \cite{holland1977}. The solution is computed in a separate thread and applied three frames later, so that no frame has to wait for it.

\textbf{Odometry.} With the current scale estimate $e^{s}$, the residual is
\begin{equation}
\mathbf{r}^{o}_k=\begin{bmatrix}\R(\psi_{k-1})^\top(\p_k-\p_{k-1})-e^{s}\,\mathbf{t}_k\\ \psi_k-\psi_{k-1}-\delta_k\end{bmatrix}.
\label{eq:odo}
\end{equation}
The standard deviations grow with the step length $\|\mathbf{t}_k\|$: 1\,\% in translation and $0.02\degs$ per meter in heading.

\textbf{Direction.} The direction of motion $\psi_k+\mu_k$, where $\mu_k$ is the direction of the front-end displacement over the next five frames in the vehicle frame, should equal that of the road:
\begin{equation}
r^{d}_k=(\psi_k+\mu_k-\theta_k)/\sigma_d,\qquad \sigma_d=1.5\degs.
\label{eq:dir}
\end{equation}
The factor is added every five frames, but only on straight samples and only while the vehicle is not turning.

\textbf{Chord.} Errors in the direction of an OSM way average out over its length. For each run of frames $a,\dots,b$ on the same way with $L=\|\p_b-\p_a\|\ge 30\m$ we compare the chord of the trajectory with the chord of the road:
\begin{equation}
r^{c}_{ab}=\frac{\angle(\p_b-\p_a)-\angle(\mathbf{c}_b-\mathbf{c}_a)}{\max\!\left(0.5\degs\cdot100\m/L,\;0.2\degs\right)}.
\label{eq:chord}
\end{equation}
The chord is also valid on curved roads, and a single factor per way avoids counting the same map error in every frame. A constant lateral offset between the vehicle and the polyline cancels in both \eqref{eq:dir} and \eqref{eq:chord}. Both are dropped if the residual angle exceeds $5\degs$.

\textbf{Corridor.} The position across the road is constrained only outside the corridor:
\begin{equation}
r^{l}_k=\left([d_k-d_{\max}]_+-[d_{\min}-d_k]_+\right)/\sigma_l,\quad \sigma_l=0.3\m.
\label{eq:lane}
\end{equation}
The residual is zero everywhere inside the corridor. The factor is used for poses up to $2\m$ outside a corridor, but not on ramps or within $100\m$ of their ends, because OSM widths do not include merging lanes.

None of these three factors pulls the vehicle toward the centerline: direction and chord are independent of its lateral offset, and the corridor acts only at its edges.

\subsection{Ambiguous Association}\label{sec:assoc}
A map factor is added only if exactly one way is a candidate. Counting ways naively is too strict on divided roads. The opposite carriageway lies only 10 to 15\,m away, and OSM splits one carriageway into many ways at bridges and tag changes, so that no frame on the highway of sequence 01 has a unique candidate. For direction and chord factors we therefore ignore the opposite one-way carriageway, and we count ways that continue each other without a junction (a \emph{chain}) as one. Crossing and branching roads still count, so junctions remain ambiguous.

\subsection{Scale Filter}\label{sec:scale}
In a bend, the map fixes the position along the road and thereby reveals the scale of the odometry on the road before it. We make this information explicit. The window solve itself keeps the scale fixed. After its last iteration, we add the scale as one more variable to the normal equations and eliminate the poses. This gives an observed log-scale $s_{\mathrm{obs}}$ and its variance $v$. A scalar Kalman filter tracks $s$, with an initial standard deviation $\sigma_0$, a random walk of $0.001$ per $\sqrt{100\m}$, and the measurement variance
\begin{equation}
R=\max\!\left(v,\,(1\m/L_w)^2\right)\cdot n_w/10,
\end{equation}
where $L_w$ is the length of the window. The first factor expresses that the map gives a position in a bend to within about 1\,m. The second accounts for the fact that consecutive windows of $n_w$ frames share most of their data. Innovations are clipped at two standard deviations. On straight roads, $v$ is large and the filter keeps its value. The initial value $\sigma_0=0.005$ stands for the scale error to be expected from the front-end. It is the only parameter of the localizer that depends on the front-end; for the baseline, which is 1.1\,\% too short on average, we use 0.015.

\subsection{Safeguards and Re-Localization}
A solution that moves the newest pose by more than $5\m$ or $2\degs$ is rejected. If three consecutive solutions ask for the same correction, it is accepted; otherwise, a drift that has once exceeded the threshold would never be corrected.

Every $50\m$, the last $200\m$ of the trajectory are matched to the road network as a rigid shape. For a transform $\mathbf{T}\in\mathrm{SE}(2)$ the cost is
\begin{equation}
C(\mathbf{T})=\sum_i\min\!\left([D_{b(i)}(\mathbf{T}\p_i)-2\m]_+,\;8\m\right)^2,
\end{equation}
where $D_b$ is a distance field to the roads whose direction falls in the bin $b$ of the heading at point $i$. We search $\pm25\m$ and $\pm4\degs$ on a grid. The best transform is accepted if it moves the pose by at least $8\m$, at least halves the cost, fits with a mean squared residual below $0.25\m^2$, and is unique: all near-optimal transforms must lie within $5\m$ of it. A straight road fails the last test, so the match waits for a bend. After a match, the window restarts from the matched segment.

\subsection{Real-Time Output}
The difference between the newest solved pose and the front-end defines a correction in the map frame. The output follows this correction with a time constant of 30 frames and changes by at most $0.03\m$ and $0.03\degs$ per meter driven, so that no solution causes a jump. For $100\m$ after a re-localization, the limits are $0.2\m$ and $0.2\degs$ per meter. Besides this global pose, the system publishes a \emph{local} odometry, that is, the front-end poses with the estimated scale but without map corrections, for modules that need smooth relative motion.

\subsection{On-Road Constraint on the Published Pose}\label{sec:onroad}
The corridor factor is soft and the output lags the solution, so the published pose can still leave the road. Making this factor stronger does not help: a corridor states where the vehicle can be, not where it was measured to be, and the estimate gets worse when the corridor is treated as a strong measurement (Section~\ref{sec:abl}). We therefore separate the two: the estimator remains free, and a last step shifts only the published pose sideways, back onto the road (Fig.~\ref{fig:factors}c). This step has to answer two questions: to which road does the pose belong, and how fast may it move? Algorithm~\ref{alg:track} lists both parts.

\textbf{Which road.} A tracker remembers the way that the output is on and returns the shortest lateral move into its corridor. The tracked road is followed up to a distance of $15\m$, which matters on tight ramps, where an along-track error pushes the pose out of the bend. A new road is taken only within $3\m$, or within $15\m$ while the heading is steady (at most $10\degs$ of change in five frames). Without this condition, the heading of a turning vehicle can momentarily match another road, and the pose would be pulled there. At a fork, both roads share the pavement. A pose between the tracked road and a road that shares a map node with it, at most $10\m$ apart, is therefore left alone.

\textbf{How fast.} Applied at once, the shift would make the pose jump whenever a road is entered, changed or left, by up to $5.9\m$ in our data (Section~\ref{sec:onroadexp}). We therefore keep the shift $\mathbf{s}$ between the estimate and the published pose as a state that changes by at most $0.2\m$ per meter driven and $0.3\m$ per frame, with a soft start and end over $3\m$. Where it is not needed, the shift fades by $0.03\m$ per meter, and when a correction moves the estimate toward the published pose, the shift is reduced by the same amount. A gradual shift comes too late if it starts when the pose is already outside, which is typical for the end of a turn. While the pose is on its road, the tracker is therefore also asked about the pose predicted 4, 8 and $12\m$ ahead on an arc with the current curvature.

\begin{algorithm}[t]
\caption{On-road constraint for one published pose}\label{alg:track}
\KwIn{estimate $(\p,\psi)$ after a step of length $\Delta$; state: shift $\mathbf{s}$, tracked way $w$ (may be empty)}
\SetKwFunction{Track}{Track}\SetKwProg{Fn}{function}{}{}
remove from $\mathbf{s}$ what the last correction of the estimate has covered\;
$\mathbf{b}\leftarrow\mathbf{s}$, shortened by $0.03\,\Delta$\;
$\mathbf{m}\leftarrow$ \Track{$\p+\mathbf{b},\psi$}\;
\lIf{$\mathbf{m}=\mathbf{0}$}{$\mathbf{m}\leftarrow$ the move needed by the pose predicted 4, 8 or $12\m$ ahead}
move $\mathbf{s}$ toward $\mathbf{b}+\mathbf{m}$ by at most $\min(0.2\,\Delta,\,0.3\m)$\;
\Return $\p+\mathbf{s}$\;
\BlankLine
\Fn{\Track{$\mathbf{q},\psi$}}{
$\mathcal{C}\leftarrow$ direction-compatible ways within $15\m$ of their corridor\;
\lIf{$\mathcal{C}=\emptyset$}{\Return $\mathbf{0}$}
\If{$\mathbf{q}$ is inside a corridor of $\mathcal{C}$}{$w\leftarrow$ that way (prefer $w$, then its chain)\; \Return $\mathbf{0}$\;}
\eIf{$\mathcal{C}$ contains $w$ or a way of its chain}{$c\leftarrow$ the one with the smallest violation\;
\If{$\mathbf{q}$ lies between $c$ and a way that forks off}{$w\leftarrow$ the nearer of the two\; \Return $\mathbf{0}$\;}}{
$c\leftarrow$ the way of $\mathcal{C}$ with the smallest violation\;
\If{violation $>3\m$ {\bf and} heading not steady}{$w\leftarrow\emptyset$\; \Return $\mathbf{0}$\;}}
$w\leftarrow c$\;
\Return $\left(\mathrm{clip}(d,d_{\min},d_{\max})-d\right)\n$\;}
\end{algorithm}

\section{Globally Consistent Mapping}\label{sec:map}
Much of what constrains a frame is observed only later: the bend that reveals the scale, a loop, or a match of the trajectory shape. For the localizer, this information comes too late, since a frame that leaves the window is final. A map, in contrast, does not need its poses immediately, and they may still change. The mapping layer therefore runs in parallel to the localizer and repeatedly solves for all frames of the drive so far: about every 10\,s, right after a re-localization, and when the drive pauses or ends. Every solution starts from the current estimates of the localizer, not from the previous solution. The last solution is thus the same as if the drive had been processed only at its end.

\subsection{Batch Graph with a Piecewise-Linear Scale}
The variables are all poses and the log-scales $s_0,\dots,s_M$ at knots every $300\m$ of path; $s(\ell)$ is linear in between. The cost is \eqref{eq:cost} without a window, with $s(\ell_k)$ in \eqref{eq:odo}, plus
\begin{equation}
\sum_{m}\frac{(s_m-\hat s)^2}{\hat\sigma^2}+\sum_m\frac{(s_{m+1}-s_m)^2}{q^2\,\Delta\ell/100\m}+\sum_{k\in\mathcal{A}}\rho\!\left(\frac{\p_k-\p^{\mathrm{fix}}_k}{1.5\m}\right).
\label{eq:backend}
\end{equation}
The first term is a prior from the current state $(\hat s,\hat\sigma)$ of the scale filter, with $\hat\sigma\ge0.002$, and the second is the random walk of the filter. Where the filter has converged, the batch stays near its value. Where it had no information, as on a straight highway, the scale is free. The third term keeps the frames $\mathcal{A}$ of an accepted shape match where the match put them. The match thus acts as a map fix that the odometry before it has to meet, and the correction is spread over the path that led there.

In every iteration, all OSM factors are associated anew, now with the whole trajectory so far. On ramps, where the localizer uses no corridor factor, the tracker of Algorithm~\ref{alg:track} supplies one along the continuous trajectory. Since each knot is coupled to hundreds of odometry factors, we first eliminate the poses with a sparse factorization and then solve the small dense system of the knots.

\subsection{Loop Closure}\label{sec:loop}
Loop detection usually searches a database by appearance \cite{dbow2}. We need no such search: the map keeps the position error at a few meters over the whole drive, so candidates can be found by position alone. A keyframe is stored every $5\m$: up to 3000 ORB features \cite{orb2011} with 3-D points up to $40\m$ from semi-global matching \cite{sgm2008}, and no image. Every tenth frame is compared with the nearest keyframe that lies within $10\m$ and $30\degs$ and at least $150\m$ of path earlier. Features are matched with a ratio test, and the relative pose is computed by EPnP \cite{epnp2009} in RANSAC \cite{ransac1981} with a threshold of 2 pixels, followed by a refinement on the inliers. A loop needs 40 inliers and must agree with the estimated relative pose within $6\m$ and $10\degs$. This last test uses the map again: it rejects matches that look plausible but belong to a different place.

Verified loops enter the next solution of the batch graph as relative-pose factors with standard deviations of $0.4\m$ and $0.5\degs$ and a Cauchy kernel, which plays the role of switchable constraints \cite{sunderhauf2012,dcs2013}. They are not used for the real-time pose.

\subsection{Height Chain}
OSM roads carry no height, and the planar graph leaves the front-end height untouched. After several kilometers it has drifted by many meters, and a street that is driven twice appears twice in the map, one layer above the other. A loop, however, also measures the vertical offset $h_{ij}$ between its two frames. After the planar solution, we find the heights $z_k$ by
\begin{equation}
\min_{z}\sum_k\frac{(z_k-z_{k-1}-\Delta z_k)^2}{(0.03\,\|\mathbf{t}_k\|)^2}+\sum_{(i,j)}\rho\!\left(\frac{z_j-z_i-h_{ij}}{0.2\m}\right),
\label{eq:height}
\end{equation}
with the height increments $\Delta z_k$ of the front-end and a fixed start. Apart from the kernel, the problem is linear. The height chain makes the heights of revisited places consistent, but not absolute, since the map contains no height.

\subsection{Dense Map}
Every second stereo pair is matched by semi-global matching \cite{sgm2008} with a left-right check and fused into voxels of $0.1\m$. Around every pixel, a plane is fitted to the disparity in a window of $11\times11$ pixels; it smooths the depth and gives the direction of the surface. The pixels are fused in a truncated signed distance function \cite{curless1996}. The distance is measured perpendicular to the plane of the pixel \cite{bylow2013} and weighted by its accuracy. This matters most for the road, which is seen at a shallow angle: with distances along the viewing ray, the truncation band around the road would be thinner than a voxel, and its surface would have holes. We use only depths with a predicted error below $1\m$, which on KITTI means up to $28\m$. A voxel is kept if it was measured in at least two of the matched pairs, over at least $2\m$ of the drive, and was not seen through more often than it was measured. Leaves, poles and other places without a surface are represented by the average point of each voxel, kept under the same conditions.

\textbf{Following the trajectory.} Every solution of the batch graph moves all frames a little, and fusing their images again each time would be too slow. We therefore separate the fusion from the corrections. The fusion runs along the local odometry, which contains no corrections and is accurate over the few tens of meters in which a place is in view, and it covers only the surroundings of the vehicle, like the moving volume of \cite{whelan2015}. Surfaces that have been out of view for $8\m$ of travel leave the fusion as points, and points without a surface after $20\m$. Each point is stored in the camera frame of the last pair that measured it, similar to surfels that are attached to keyframes \cite{wang2019}. A new solution moves every point rigidly with its frame and thus corrects the whole map without using any image. Frames newer than the solution follow its last pose by the local odometry. Where a street is driven again, both passes are stored, and in every cell of $1\m$ the map shows the pass that measured it from closer range.

\textbf{Final map.} After the last solution, the images are fused once more along the final trajectory. This joins the passes of a street into one surface.

\section{Experiments}\label{sec:exp}
\subsection{Setup}
\textbf{Data.} We use the KITTI odometry sequences \cite{kitti2012,kitti2013} 00 to 10 except 03, for which no georeference is available. The raw recordings contain 22\,510 stereo pairs over 21.6\,km; the 22\,399 pairs with a reference pose are evaluated. Sequence 01 is a highway; we call the other nine \emph{city}. The OSM data date from 2026, 15 years after the recordings, and are used without edits. The road data, here and in all figures, are \copyright{} OpenStreetMap contributors, available under the Open Database License.

\textbf{Online protocol.} Raw stereo pairs are published at their original timestamps, 10\,Hz, without waiting for the estimator. The complete system, with the improved front-end, loop closure and the mapping layer, processes every sequence in this way without dropping a frame. The map trajectory in the tables is the last solution, at the end of the drive; Section~\ref{sec:during} evaluates the solutions during the drive. The reference is used only for the first pose and for the evaluation. The ablations, the results on other front-ends and the map trajectory without loops are obtained by replaying the recorded front-end poses through the same code, which reproduces the online output of the complete system.

ORB-SLAM3 \cite{orbslam3} processes the same images at their original rate, with the official code, the settings of its authors for KITTI, and loop closing, and starts from the same first pose. We report the median of three runs, for the pose returned at each frame and for the final trajectory.

\textbf{Metrics.} We report errors in the map frame without alignment, since the purpose of the map is a georeferenced pose: the root mean square (RMSE) and the mean of the horizontal position error, and its lateral and along-track parts. For local accuracy, we report the KITTI translation error $t_\mathrm{rel}$ over 100 to 800\,m \cite{kitti2012} and the relative error over 1\,s \cite{zhang2018}. A frame counts as \emph{outside} if it lies more than $0.2\m$ outside the nearest direction-compatible corridor. In 3.4\,\% of the city frames no compatible road lies within $15\m$; these are not counted as outside. A \emph{jump} is a frame in which the published pose moves by more than $0.5\m$ beyond the odometry. Every output is causal (C: uses only past frames), delayed (D: final when the frame leaves the window, about 80\,s later) or batch (B: the whole drive).

\subsection{Stereo Front-End}\label{sec:fevers}
\begin{table*}[t]
\centering
\begin{minipage}[t]{0.425\textwidth}
\centering
\caption{Stereo Odometry on KITTI: SOFT2 as Published, Re-Implemented (Base), and Improved}
\label{tab:odometry}
\footnotesize\setlength{\tabcolsep}{4.2pt}
\begin{tabular}{@{}l rrr rrr@{}}
\toprule
 & \multicolumn{3}{c}{$t_\mathrm{rel}$ (\%)} & \multicolumn{3}{c}{$r_\mathrm{rel}$ ($^\circ$/100\,m)} \\
\cmidrule(lr){2-4}\cmidrule(l){5-7}
 & SOFT2 & Base & Improved & SOFT2 & Base & Improved \\
 & \cite{soft2} & & (ours) & \cite{soft2} & & (ours) \\
\midrule
00 & \textbf{0.65} & 1.10 & 0.74 & 0.29 & 0.33 & \textbf{0.26} \\
01 & 1.05 & 0.73 & \textbf{0.58} & \textbf{0.13} & 0.25 & 0.21 \\
02 & \textbf{0.67} & 0.87 & 0.72 & 0.23 & 0.25 & \textbf{0.22} \\
04 & \textbf{0.52} & 0.85 & 0.72 & 0.15 & 0.12 & \textbf{0.07} \\
05 & \textbf{0.57} & 1.04 & 0.61 & 0.22 & 0.28 & \textbf{0.20} \\
06 & 0.60 & 0.68 & \textbf{0.59} & \textbf{0.23} & 0.27 & \textbf{0.23} \\
07 & \textbf{0.45} & 1.26 & 0.59 & \textbf{0.29} & 0.35 & 0.31 \\
08 & \textbf{0.91} & 1.45 & 1.04 & \textbf{0.26} & 0.30 & \textbf{0.26} \\
09 & 0.75 & 0.91 & \textbf{0.73} & 0.22 & 0.20 & \textbf{0.18} \\
10 & \textbf{0.74} & 1.34 & 0.84 & \textbf{0.22} & 0.31 & 0.27 \\
\midrule
Mean & \textbf{0.691} & 1.022 & 0.716 & 0.224 & 0.265 & \textbf{0.221} \\
\bottomrule
\end{tabular}

\vspace{2pt}
\parbox{0.98\textwidth}{\scriptsize Scored like the KITTI benchmark: segments of 100 to 800\,m, trajectories as estimated. SOFT2: values published in \cite{soft2} for the default calibration. Bold: lowest of the three.}
\end{minipage}\hfill
\begin{minipage}[t]{0.565\textwidth}
\centering
\caption{Ablation of the Front-End, Mean of Ten Sequences}
\label{tab:parts}
\footnotesize\setlength{\tabcolsep}{3.4pt}
\begin{tabular}{@{}l rrrrr rrr@{}}
\toprule
 & \multicolumn{5}{c}{Odometry alone} & \multicolumn{3}{c}{RMSE (m)} \\
\cmidrule(lr){2-6}\cmidrule(l){7-9}
 & $t_\mathrm{rel}$ & $r_\mathrm{rel}$ & Yaw & Roll/p. & Scale & VO & RT & Map \\
 & (\%) & \multicolumn{3}{c}{($^\circ$/100\,m)} & (\%) & & & \\
\midrule
Base (SOFT2 re-implemented) & 1.022 & 0.265 & 0.144 & 0.203 & 1.11 & 5.93 & 2.78 & 1.65 \\
\midrule
$-$ offset, extrinsics free & 0.907 & \textbf{0.208} & 0.127 & \textbf{0.147} & 0.95 & 5.79 & 2.96 & 1.56 \\
$-$ offset, extrinsics fixed & 0.732 & 0.220 & 0.124 & 0.163 & 0.24 & 5.19 & 2.54 & \textbf{1.48} \\
$-$ robust kernel & 0.801 & 0.257 & 0.153 & 0.183 & 0.24 & 6.22 & 2.44 & 1.62 \\
$-$ principal point & 0.735 & 0.244 & \textbf{0.119} & 0.198 & 0.20 & \textbf{4.24} & \textbf{2.31} & 1.52 \\
\midrule
Improved (all parts) & \textbf{0.716} & 0.221 & 0.130 & 0.161 & \textbf{0.19} & 4.99 & 2.33 & 1.58 \\
\bottomrule
\end{tabular}

\vspace{2pt}
\parbox{0.98\textwidth}{\scriptsize $-$: improved front-end without this part. Without the far-point offset, the extrinsics are either free in every frame, as in the base version, or fixed to the calibration. Yaw, roll/p.: parts of $r_\mathrm{rel}$ about the vertical axis and about the two horizontal axes. Scale: mean absolute error of the trajectory length. VO, RT, Map: horizontal RMSE of the front-end, of the real-time pose, and of the map trajectory without loops, both replayed on the front-end.}
\end{minipage}
\end{table*}

\textbf{Comparison with SOFT2.} Table~\ref{tab:odometry} lists, per sequence, the values published for SOFT2, our re-implementation, and the improved version. The re-implementation does not reach the published accuracy: its mean errors are 1.02 against 0.69\,\% in translation and 0.265 against 0.224$\degs$/100\,m in rotation. All of its trajectories are too short, by 1.1\,\% on average. Since SOFT2 frees its extrinsics in every frame as well, we attribute this bias to our matches rather than to the free extrinsics themselves. The three changes lower both errors in all ten sequences, to 0.72\,\% and 0.221$\degs$/100\,m. The mean rotation error then matches the published one, and the mean translation error is 4\,\% larger. The improvement refers to our implementation and does not necessarily carry over to the original.

\textbf{What each part contributes.} Table~\ref{tab:parts} removes one part at a time. All parts together lower the real-time error of the complete system from 2.78 to 2.33\,m. It falls in nine of the ten sequences; in 09 it rises from 1.78 to 2.69\,m, because the baseline odometry is closer to the reference there (2.61 against 4.48\,m RMSE), although its relative errors are larger. The map trajectory gains little (1.65 to 1.58\,m).

\emph{Far-point offset.} If the extrinsics are free in every frame instead, the trajectories are again 0.5 to 1.6\,\% too short, and the translation error is 0.907\,\%. The rotation error is slightly lower (0.208$\degs$/100\,m). In the complete system, the real-time error rises to 2.96\,m, or to 2.79\,m if the scale prior is widened to that of the baseline; the map trajectory hardly changes (1.56\,m). On KITTI, fixed extrinsics do about as well as the offset. The translation error is 0.732\,\%. The real-time error is slightly lower in the city (1.79 against 1.85\,m) and higher on the highway (9.32 against 6.66\,m), and the map trajectory is slightly better (1.48 against 1.58\,m). The calibration between the cameras is accurate there: after the first 200 frames, the estimated offset stays within 0.2\,px (0.3\,px in 01). The offset matters where this calibration is wrong. If we shift the right images of 07 by $+2$ and $-2$\,px, the translation error is 2.97 and 2.51\,\% with fixed extrinsics and 0.93 and 1.34\,\% with free ones. With the offset it stays at 0.65 and 0.58\,\% (0.59\,\% unshifted).

\emph{Robust kernel.} Without it, the translation error rises from 0.716 to 0.801\,\%, the rotation error from 0.221 to 0.257$\degs$/100\,m, and the RMSE of the front-end from 4.99 to 6.22\,m, mainly on the highway (10.21 to 14.92\,m). The map hides a part of this: the real-time error rises only from 2.33 to 2.44\,m, that of the map trajectory from 1.58 to 1.62\,m. The width $\kappa$ was selected on 00, 01, 05 and 07; on the other six sequences, the kernel lowers the translation error from 0.864 to 0.773\,\%.

\emph{Principal point.} It lowers the rotation error in eight of the ten sequences, on average from 0.244 to 0.221$\degs$/100\,m. All of this gain is in roll and pitch, while the heading error rises slightly. The estimated errors have the same sign in all nine sequences with turns, $-1.3$ to $-4.9$\,px in the column and $0.8$ to $3.9$\,px in the row. The horizontal trajectories do not gain from it: the RMSE of the front-end is 4.24\,m without and 4.99\,m with it, that of the real-time pose 2.31 and 2.33\,m, and that of the map trajectory 1.52 and 1.58\,m. The part therefore benefits applications that need the full attitude, not those that use only the planar pose.

\textbf{Other data.} The kernel and the principal point are further evaluated on two drives of the KAIST Urban dataset \cite{kaist}, with the parameters used on KITTI and without the map. Compared with the version that has only the far-point offset, the aligned trajectory error falls from 12.4 to 5.8\,m on urban27 (5.2\,km) and from 23.4 to 13.1\,m on urban37 (11.7\,km), and the rotation error from 0.32 to 0.24 and from 0.20 to 0.17$\degs$/100\,m. The translation error over segments does not improve (1.03 to 1.09\,\% and 1.26 to 1.30\,\%).

\subsection{Localization Accuracy}\label{sec:acc}
\begin{table*}[t]
\centering
\caption{Accuracy of \sysname{} on KITTI without Alignment to the Reference}
\label{tab:main}
\footnotesize\setlength{\tabcolsep}{4.2pt}
\begin{tabular}{@{}l c rrrrrrrrrr r r@{}}
\toprule
 & Type & 00 & 01 & 02 & 04 & 05 & 06 & 07 & 08 & 09 & 10 & City & All \\
Path length (km) & & 3.7 & 2.5 & 5.1 & 0.4 & 2.2 & 1.2 & 0.7 & 3.2 & 1.7 & 0.9 & & \\
\midrule
\multicolumn{14}{@{}l}{\textit{Horizontal position error, RMSE (m)}}\\
VO front-end & C & 5.49 & 10.21 & 6.19 & 1.29 & 2.69 & 3.04 & 1.20 & 11.64 & 4.48 & 3.61 & 4.40 & 4.99 \\
Real-time, before the on-road constraint & C & 2.17 & 6.76 & 2.43 & 1.22 & 1.39 & 1.16 & 1.30 & 3.27 & 2.79 & 1.68 & 1.93 & 2.42 \\
Real-time output & C & 2.11 & 6.66 & 2.35 & 1.22 & 1.38 & 1.15 & 1.29 & 2.79 & 2.69 & \textbf{1.65} & 1.85 & 2.33 \\
Sliding-window estimate & D & \textbf{1.74} & 7.17 & 1.60 & \textbf{1.21} & 1.30 & 1.05 & 1.12 & 1.80 & 1.86 & 1.80 & 1.50 & 2.07 \\
Map trajectory, no loops & B & 1.83 & \textbf{2.97} & 1.55 & \textbf{1.21} & 1.35 & 1.13 & 1.08 & \textbf{1.61} & \textbf{1.34} & 1.73 & 1.42 & 1.58 \\
Map trajectory, with loops & B & 1.99 & $=$ & \textbf{1.49} & $=$ & \textbf{0.83} & \textbf{0.89} & \textbf{0.41} & $=$ & $=$ & $=$ & \textbf{1.28} & \textbf{1.45} \\
\midrule
ORB-SLAM3 stereo \cite{orbslam3}, real-time pose & C & 5.61 & 33.50 & 7.93 & 0.31 & 4.46 & 2.90 & 2.97 & 8.36 & 4.86 & 4.28 & 4.63 & 7.52 \\
ORB-SLAM3 stereo, final trajectory & B & 5.51 & 33.52 & 6.11 & 0.29 & 1.43 & 2.36 & 0.72 & 8.36 & 3.52 & 4.27 & 3.62 & 6.61 \\
\midrule
\multicolumn{14}{@{}l}{\textit{Frames outside the OSM driving corridors (\%)}}\\
VO front-end & C & 41.7 & 62.1 & 34.8 & 0.0 & 30.3 & 45.6 & 2.7 & 85.8 & 28.9 & 33.3 & 33.7 & 36.5 \\
Real-time, before the on-road constraint & C & 8.2 & 29.9 & 8.1 & 0.0 & 3.5 & 7.7 & 3.3 & 24.8 & 12.1 & 4.5 & 8.0 & 10.2 \\
Real-time output & C & 1.3 & 0.5 & 0.6 & 0.0 & 0.0 & 1.8 & 0.0 & 2.2 & 0.4 & 0.4 & 0.7 & 0.7 \\
Map trajectory, no loops & B & 1.1 & 2.0 & 0.6 & 0.0 & 0.0 & 2.3 & 1.3 & 2.2 & 0.9 & 0.7 & 1.0 & 1.1 \\
Reference trajectory &  & 8.9 & 2.7 & 6.3 & 0.0 & 9.8 & 18.2 & 1.5 & 9.1 & 2.3 & 0.8 & 6.3 & 6.0 \\
\bottomrule
\end{tabular}

\vspace{2pt}
\parbox{0.97\textwidth}{\scriptsize C: causal, D: delayed, B: batch. City: mean without 01. Bold: lowest error in the column among the outputs of \sysname{}. $=$: no loops, same as the row above. ORB-SLAM3: median of three runs.}
\end{table*}

\begin{figure*}[t]
\centering
\includegraphics[width=\textwidth]{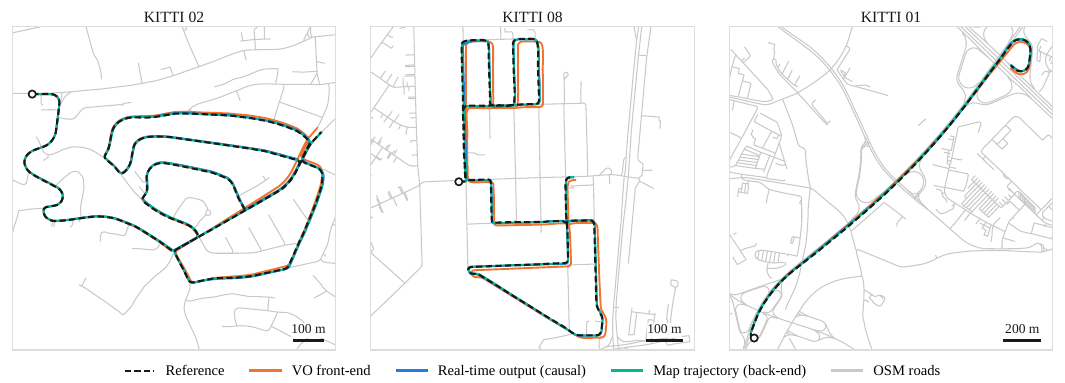}
\caption{Online trajectories on the OSM roads for two city sequences and the highway sequence, not aligned. The circle marks the start. The real-time and the map trajectories mostly coincide with the reference at this scale.}
\label{fig:traj}
\end{figure*}

With the map, the average RMSE falls from 4.99\,m for the front-end to 2.33\,m for the real-time output, a reduction of 58\,\% in the city and 35\,\% on the highway (Table~\ref{tab:main}, Fig.~\ref{fig:traj}). The real-time output is better than the front-end on nine of the ten sequences; the exception is 07, where the RMSE of the odometry alone is only 1.20\,m. The map trajectory reaches 1.58\,m without and 1.45\,m with loops. Without loops it is at least as accurate as the window estimate on seven sequences and less than 0.1\,m worse on the other three.

ORB-SLAM3 has a mean RMSE of 7.52\,m for the pose that it returns at each frame and of 6.61\,m for its final trajectory, in which the loops are closed. Our real-time output is more accurate than the former and our map trajectory with loops more accurate than the latter in every sequence but 04, a straight road of 400\,m on which the map cannot correct the along-track error of our odometry (1.22 against 0.31\,m). The largest gap is on the highway, where the trajectory of ORB-SLAM3 is too short and its error reaches 33.5\,m. ORB-SLAM3 does not use a map, so the comparison shows what the road network adds; Section~\ref{sec:pub} compares methods that use one.

\begin{table}[t]
\centering
\caption{Error Components of the Outputs of \sysname{}}
\label{tab:detail}
\footnotesize\setlength{\tabcolsep}{4.4pt}
\begin{tabular}{@{}l rrrrrr@{}}
\toprule
 & RMSE & Lateral & Along & Heading & $t_\mathrm{rel}$ & RPE$_{1\,\mathrm{s}}$ \\
 & (m) & (m) & (m) & (deg) & (\%) & (m) \\
\midrule
\multicolumn{7}{@{}l}{\textit{City, mean of nine sequences}}\\
VO front-end & 4.40 & 3.11 & 3.02 & 0.67 & 0.72 & \textbf{0.14} \\
Local odometry & 4.37 & 3.09 & 3.00 & 0.67 & 0.73 & \textbf{0.14} \\
Before constraint & 1.93 & 1.33 & 1.38 & 0.44 & 0.76 & 0.17 \\
Real-time output & 1.85 & 1.24 & 1.34 & 0.44 & 0.76 & 0.21 \\
Window estimate & 1.50 & 1.04 & 1.04 & \textbf{0.39} & 0.69 & 0.19 \\
Map trajectory & \textbf{1.42} & \textbf{1.00} & \textbf{0.99} & \textbf{0.39} & \textbf{0.66} & \textbf{0.14} \\
\midrule
\multicolumn{7}{@{}l}{\textit{Highway, sequence 01}}\\
VO front-end & 10.21 & 6.86 & 7.57 & 1.10 & \textbf{0.63} & \textbf{0.21} \\
Local odometry & 10.22 & 6.86 & 7.58 & 1.10 & \textbf{0.63} & \textbf{0.21} \\
Before constraint & 6.76 & 3.15 & 5.98 & 0.94 & 1.55 & 0.59 \\
Real-time output & 6.66 & 2.59 & 6.14 & 0.94 & 1.66 & 0.79 \\
Window estimate & 7.17 & 3.74 & 6.12 & 0.65 & 1.45 & 1.32 \\
Map trajectory & \textbf{2.97} & \textbf{2.44} & \textbf{1.69} & \textbf{0.45} & 0.72 & \textbf{0.21} \\
\bottomrule
\end{tabular}

\vspace{2pt}
\parbox{0.97\columnwidth}{\scriptsize All errors in the units of the map frame (Section~\ref{sec:frames}). This changes $t_\mathrm{rel}$ of the front-end slightly against Table~\ref{tab:odometry}, where its trajectory is scored as estimated. Map trajectory: without loops.}
\end{table}

Table~\ref{tab:detail} splits the error into its components. In the city, frequent turns make both the lateral and the along-track position observable, and the map reduces both by a similar amount. On the highway, the real-time pose keeps 6.14\,m of along-track error, which the road cannot constrain until the end of the drive. The table also shows the price of a global pose: corrections and on-road shifts enter the published pose and raise its error over 1\,s above that of the front-end (0.21 against 0.14\,m in the city, 0.79 against 0.21\,m on the highway). The local odometry contains neither of them and is as accurate as the front-end.

\subsection{Staying on the Road}\label{sec:onroadexp}
\begin{figure}[t]
\centering
\includegraphics[width=\columnwidth]{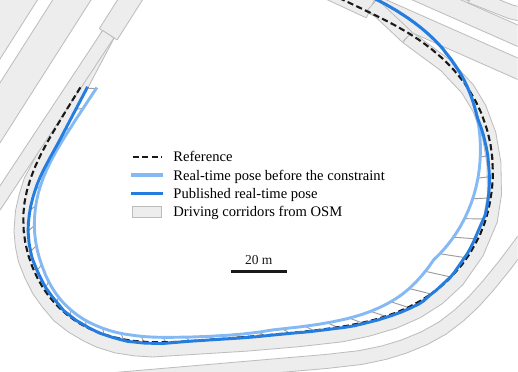}
\caption{Real-time pose on the ramp at the end of sequence 01 before and after the on-road constraint. The along-track error pushes the unconstrained pose out of the bend; gray lines show the shift. The shift is applied gradually, and the published pose follows the ramp.}
\label{fig:lane}
\end{figure}

\begin{table}[t]
\centering
\caption{Effect of the On-Road Constraint}
\label{tab:onroad}
\footnotesize\setlength{\tabcolsep}{4.2pt}
\begin{tabular}{@{}l rr rr rr@{}}
\toprule
 & \multicolumn{2}{c}{City} & \multicolumn{2}{c}{Highway} & \multicolumn{2}{c}{Jumps} \\
\cmidrule(lr){2-3}\cmidrule(lr){4-5}\cmidrule(l){6-7}
 & RMSE & Out & RMSE & Out & No. & Max \\
\midrule
No constraint & 1.93 & 8.0 & 6.76 & 29.9 & 0 & 0.42 \\
Whole shift at once & 1.89 & 0.3 & 6.55 & 0.0 & 72 & 5.93 \\
Gradual shift (used) & 1.85 & 0.7 & 6.66 & 0.5 & 2 & 0.55 \\
\midrule
\quad $-$ prediction & 1.86 & 1.2 & 6.66 & 1.5 & 1 & 0.51 \\
\quad $-$ fork rule & 1.85 & 0.7 & 6.72 & 0.9 & 4 & 0.58 \\
\quad tracking range 3\,m & 1.87 & 1.0 & 6.64 & 7.0 & 0 & 0.41 \\
\quad $-$ turn test & 1.86 & 0.8 & 6.66 & 0.5 & 2 & 0.55 \\
\bottomrule
\end{tabular}

\vspace{2pt}
\parbox{0.97\columnwidth}{\scriptsize RMSE: horizontal (m). Out: frames outside the corridors (\%). Jumps: frames in which the pose moves by more than 0.5\,m beyond the odometry, and the largest such motion (m), all ten sequences.}
\end{table}

The on-road constraint keeps the published pose on the road without costing accuracy (Table~\ref{tab:onroad} and the lower part of Table~\ref{tab:main}). In the front-end, 36.5\,\% of the frames lie outside the corridors. Without the constraint, the localizer still leaves 8.0\,\% of the frames outside in the city and 29.9\,\% on the highway; with it, 0.7 and 0.5\,\% remain, mostly in the last meters of turns at junctions, where the shift is still in progress. Applying the whole shift at once would leave only 0.2\,\% of all frames outside, but the pose would jump in 72 frames, by up to 5.9\,m. With the gradual shift, two jumps are left, of at most 0.55\,m. Both occur on the ramp of sequence 01 just after the first re-localization, where the correction and the shift add up. The RMSE even falls slightly, from 1.93 to 1.85\,m in the city and from 6.76 to 6.66\,m on the highway. Fig.~\ref{fig:lane} shows the ramp at the end of sequence 01, on which the pose is shifted by up to 9.4\,m.

The other rows change one rule each. Without the prediction, more frames stay outside (1.2\,\% in the city, 1.5\,\% on the highway). A tracking range of only 3\,m loses the ramp (7.0\,\% outside on the highway). The fork rule and the turn test make little difference on these sequences.

The constraint is only as good as the map. The reference trajectory itself is outside the corridors in 6.0\,\% of the frames, up to 18\,\% in sequence 06, where the drawn road, its assumed width or the junction area do not match the driven path. At such places, a pose on the OSM road is not necessarily the more accurate one.

\subsection{Other Front-Ends and Published Results}\label{sec:pub}
\begin{table}[t]
\centering
\caption{Mean Horizontal Error {\upshape(m)} of OSM-Aided Odometry on the Five Sequences Reported by All Methods}
\label{tab:published}
\footnotesize\setlength{\tabcolsep}{3.4pt}
\begin{tabular}{@{}l rrrrr r@{}}
\toprule
 & 00 & 02 & 05 & 08 & 09 & Mean \\
\midrule
\multicolumn{7}{@{}l}{\textit{Published, ORB-SLAM3 front-end}}\\
ORB-SLAM3 \cite{orbslam3} & 5.28 & 5.97 & 1.40 & 7.79 & 3.14 & 4.72 \\
TOM-Odometry \cite{tomodometry} & 1.30 & 1.70 & 2.30 & 2.30 & 3.10 & 2.14 \\
Caballero et al. \cite{caballero} & 1.29 & 1.70 & 1.23 & 2.29 & 2.42 & 1.79 \\
\midrule
\multicolumn{7}{@{}l}{\textit{\sysname{} on ORB-SLAM3}}\\
ORB-SLAM3, without loops & 7.36 & 5.84 & 3.38 & 8.12 & 4.83 & 5.91 \\
ORB-SLAM3, with loops & 4.89 & 5.23 & 1.36 & 7.66 & 3.06 & 4.44 \\
Localizer output & 1.94 & 2.12 & 0.86 & 1.58 & 2.62 & 1.82 \\
Map trajectory, no loops & 1.55 & 1.39 & 0.91 & 1.19 & 1.08 & 1.22 \\
\midrule
\multicolumn{7}{@{}l}{\textit{\sysname{} on the improved SOFT2}}\\
VO front-end & 4.62 & 4.52 & 2.23 & 11.41 & 3.99 & 5.35 \\
Real-time output & 1.85 & 2.03 & 1.16 & 2.46 & 2.45 & 1.99 \\
Window estimate & 1.54 & 1.40 & 1.17 & 1.65 & 1.67 & 1.49 \\
Map trajectory, no loops & 1.66 & 1.34 & 1.20 & 1.47 & 1.24 & 1.38 \\
Map trajectory, with loops & 1.83 & 1.30 & 0.76 & 1.47 & 1.24 & 1.32 \\
\bottomrule
\end{tabular}

\vspace{2pt}
\parbox{0.97\columnwidth}{\scriptsize Published values are taken from \cite{caballero}. The first two blocks use the same odometry system, but not the same runs. Second block: \sysname{} applied to the final trajectories of ORB-SLAM3 with loops (median of three runs), all parameters unchanged; without loops: loop closing disabled, pose at each frame. Third block: the complete system.}
\end{table}

\textbf{Three front-ends.} Since the framework needs only relative poses, we also run it on the base front-end and on ORB-SLAM3 without loop closing. In all three cases, the real-time error is less than half that of the odometry: over the ten sequences, the RMSE falls from 5.93 to 2.78\,m on the base front-end, from 4.99 to 2.33\,m on the improved one, and from 8.55 to 3.53\,m on ORB-SLAM3. Only the scale prior $\sigma_0$ of the base differs. The map trajectories without loops reach 1.65, 1.58 and 1.52\,m: once the whole drive is available, the result hardly depends on the front-end.

\textbf{Published methods.} Table~\ref{tab:published} lists results in the metric of \cite{caballero}. The published methods correct the trajectories of ORB-SLAM3, so we apply our localizer to ORB-SLAM3 as well, with all parameters unchanged. The input is its final trajectory, since its error matches the published one (4.44 against 4.72\,m; the poses returned at each frame have 5.47\,m). The localizer output reaches 1.82\,m. This is better than TOM-Odometry (2.14\,m) and about the same as Caballero et al. (1.79\,m), who select the parameters of their method for each odometry source. The map trajectory reaches 1.22\,m, but it uses the whole drive. The final trajectory of ORB-SLAM3 also contains loop corrections that are not available in real time. With loop closing disabled and the poses returned at each frame, the localizer reaches 2.20\,m, from an odometry error of 5.91\,m.

On the improved SOFT2, the localizer lowers the error from 5.35 to 1.99\,m, and the map trajectory reaches 1.38\,m without and 1.32\,m with loops.

On all ten sequences, Caballero et al. report 3.32\,m (from 5.34\,m for the odometry). Our localizer reaches 2.67\,m on ORB-SLAM3 (from 5.48\,m) and 2.06\,m on the improved SOFT2 (from 4.35\,m). On ORB-SLAM3, most of the remaining error comes from the highway, where the scale error of its trajectory cannot be observed: the localizer lowers the error of 01 only from 26.2 to 14.4\,m, the batch solution to 2.9\,m.

\subsection{What the Batch Solution Adds}\label{sec:batch}
\begin{figure}[t]
\centering
\includegraphics[width=\columnwidth]{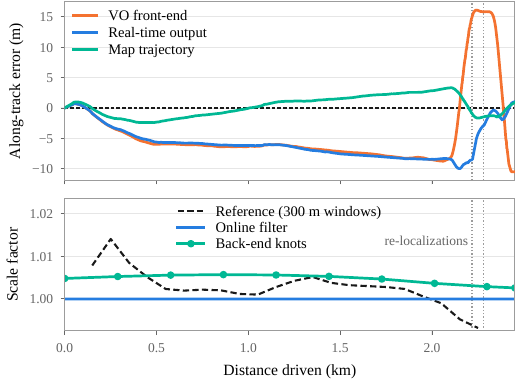}
\caption{Sequence 01. Top: along-track error. Bottom: scale of the front-end. The online filter receives no information on the straight highway and stays at one. The shape matches on the ramp (dotted) fix the position, and the batch solution spreads the correction over the 2\,km before.}
\label{fig:scale}
\end{figure}

The batch solution corrects what the localizer can no longer change. Sequence 01 shows this most clearly (Fig.~\ref{fig:scale}). Its highway is nearly straight for 2\,km. The steps of the front-end are too short at first and slightly too long at the end: compared with the reference in windows of 300\,m, the scale falls from 1.014 to 0.993. The online filter receives no information and stays at 1.000, and the real-time pose falls behind by 5.6\,m after 500\,m and by 10\,m at the ramp. There, two shape matches move the trajectory by 12.7 and 8.8\,m. For poses already published, and for poses that have left the window, this is too late. The batch solution uses the matches as anchors and spreads the correction over the road before them. The error falls from 7.17\,m for the window estimate to 2.97\,m for the map trajectory.

\begin{table}[t]
\centering
\caption{Variants of the Back-End without Loops}
\label{tab:backend}
\footnotesize\setlength{\tabcolsep}{5pt}
\begin{tabular}{@{}l rrrr@{}}
\toprule
 & City & Worst & 01 & Mean \\
\midrule
Window estimates (no back-end) & 1.50 & 1.86 & 7.17 & 1.85 \\
Full back-end & 1.42 & 1.83 & 2.97 & 1.40 \\
Scale not estimated (filter value) & 1.44 & 1.80 & 3.06 & 1.41 \\
One scale for the whole drive & 1.44 & 1.90 & 2.85 & 1.41 \\
$-$ re-localization anchors & 1.52 & 2.22 & 2.39 & 1.41 \\
$-$ tracked corridor on ramps & 1.41 & 1.83 & 5.58 & 1.61 \\
Initial instead of filtered prior & 1.41 & 1.82 & 2.97 & 1.39 \\
\bottomrule
\end{tabular}

\vspace{2pt}
\parbox{0.97\columnwidth}{\scriptsize Horizontal RMSE (m): mean of the nine city sequences, worst city sequence, highway 01. Mean: mean horizontal error over all ten sequences (m).}
\end{table}

Table~\ref{tab:backend} changes one part of the back-end at a time. The tracked corridor on ramps matters most; without it, the highway error is 5.58\,m. The anchors lower the error in sequence 09 (1.34 against 2.22\,m) and raise it in 01 (2.97 against 2.39\,m); only four shape matches occur in the ten sequences.

Estimating the scale has a small effect on these sequences, because the slack of the odometry factors absorbs the scale error of the improved front-end; one scale for the whole drive also does about as well as the piecewise-linear one. If we shorten the steps by a further 1\,\%, estimating the scale lowers the highway error from 3.83 to 2.61\,m; if we lengthen them by 1\,\%, it raises the error from 2.18 to 2.65\,m.

\subsection{Loop Closure and Dense Map}
\begin{table}[t]
\centering
\caption{Effect of Loop Closure in the Mapping Back-End}
\label{tab:loops}
\footnotesize\setlength{\tabcolsep}{2.9pt}
\begin{tabular}{@{}l r rr rr rr rr@{}}
\toprule
 & & \multicolumn{2}{c}{RMSE} & \multicolumn{2}{c}{3-D} & \multicolumn{2}{c}{Revisit} & \multicolumn{2}{c}{Height step} \\
\cmidrule(lr){3-4}\cmidrule(lr){5-6}\cmidrule(lr){7-8}\cmidrule(l){9-10}
 & Loops & w/o & with & w/o & with & w/o & with & w/o & with \\
\midrule
00 & 74 & 1.83 & 1.99 & 6.27 & 1.01 & 0.93 & 0.51 & 12.60 & 0.01 \\
02 & 26 & 1.55 & 1.49 & 2.42 & 2.45 & 2.08 & 1.10 & 1.37 & 0.03 \\
05 & 39 & 1.35 & 0.83 & 2.69 & 0.62 & 1.01 & 0.17 & 1.65 & 0.01 \\
06 & 27 & 1.13 & 0.89 & 1.48 & 0.47 & 0.72 & 0.09 & 3.75 & 0.00 \\
07 & 5 & 1.08 & 0.41 & 1.14 & 0.34 & 2.25 & 0.17 & 3.78 & 0.12 \\
\midrule
Mean & & 1.39 & 1.12 & 2.80 & 0.98 & 1.40 & 0.41 & 4.63 & 0.03 \\
\bottomrule
\end{tabular}

\vspace{2pt}
\parbox{0.97\columnwidth}{\scriptsize RMSE: horizontal, not aligned. 3-D: RMSE after rigid alignment. Revisit: mean difference between the estimated and the reference relative pose of the loop frames, horizontal. Height step: height of the second pass above the first at the same place, median, measured halfway between loop frames; it should be zero and needs no reference. All in m. 01, 04 and 10 have no revisits; 08 has them only in the opposite direction, where the views do not match; in 09, both candidates failed the geometric test.}
\end{table}

\begin{figure*}[t]
\centering
\includegraphics[width=\textwidth]{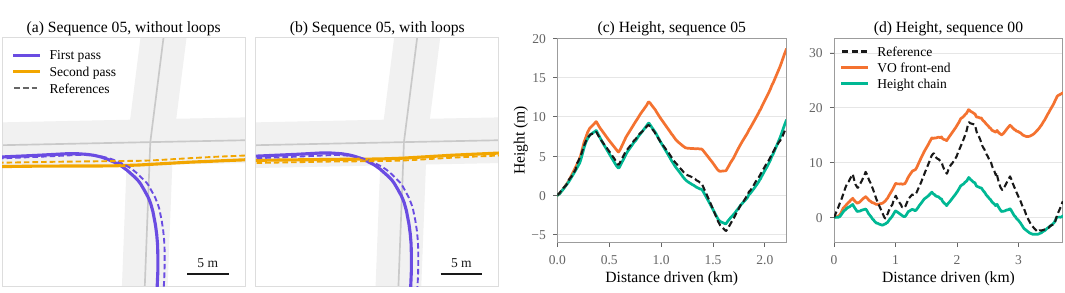}
\caption{Effect of the loops. (a), (b) Two passes through the same place in the map trajectory of sequence 05; dashed lines are the reference of each pass, gray areas the OSM corridors. The place with the largest lateral mismatch without loops is shown: the passes disagree by 1.49\,m without and by 0.06\,m with loops. (c), (d) Height of the front-end and of the height chain in sequences 05 and 00.}
\label{fig:loops}
\end{figure*}

\begin{figure*}[t]
\centering
\includegraphics[width=\textwidth]{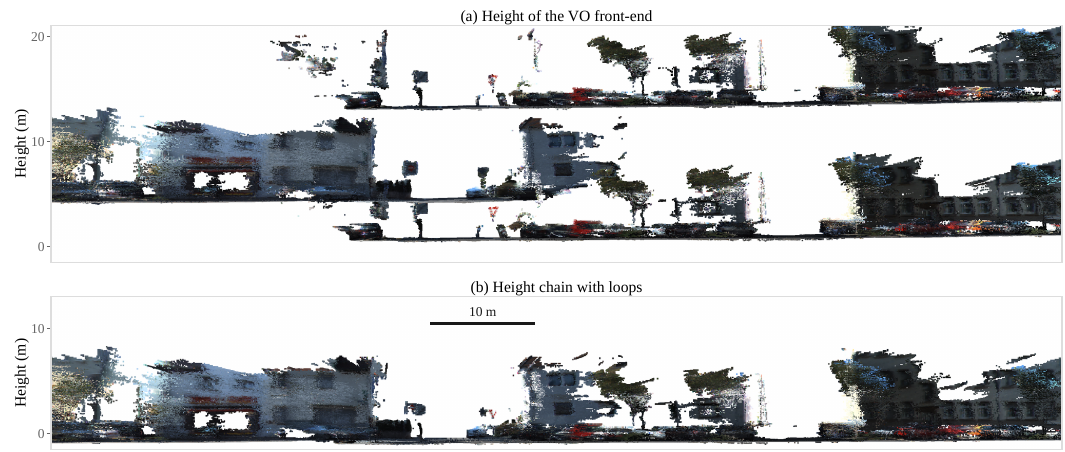}
\caption{Side view of one street in the dense map of sequence 00 (12.0 million points, 0.1\,m). The street was driven several times. (a) With the height of the front-end, it appears in several layers. (b) The height chain merges them. Both maps use the same horizontal trajectory with loops.}
\label{fig:map}
\end{figure*}

\begin{figure*}[t]
\centering
\includegraphics[width=\textwidth]{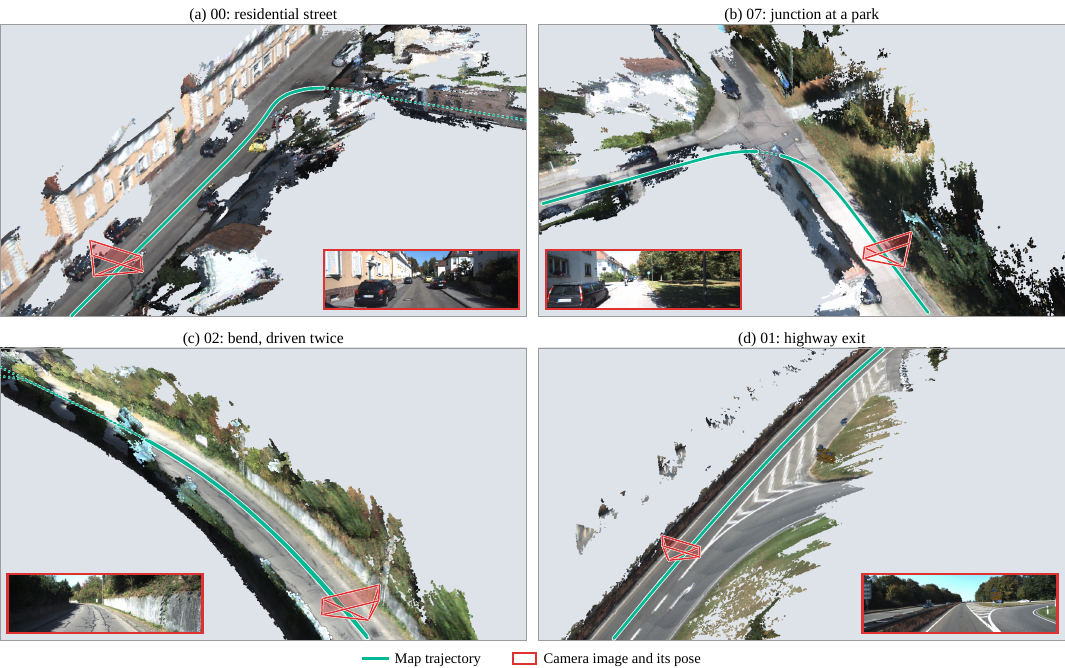}
\caption{Parts of the dense maps of four drives (0.1\,m), seen from above the road. The green line is the map trajectory, dotted where it is hidden, and the small image was taken at the pose marked in red. The bend in (c) was driven twice, about 2600 frames apart, and both passes form one road surface.}
\label{fig:dense}
\end{figure*}

The search by position alone finds reliable loops: in the five sequences with loops, it proposes 181 candidates, 171 of them pass the geometric test, and the robust kernel rejects none. Table~\ref{tab:loops} compares the map trajectories. Loops bring the two passes of a road together: their mismatch falls from 1.40 to 0.41\,m on average, and the 3-D error after alignment from 2.80 to 0.98\,m. The horizontal RMSE falls in four of the five sequences; in 00, it rises from 1.83 to 1.99\,m, since a loop makes two passes agree with each other, not with the reference, and here spreads the error of one pass to the other. The measured loops agree with the reference to 0.04 to 0.26\,m (median) in 05, 06 and 07, but only to 0.48\,m in 00 and 1.21\,m in 02. Since the loops are measured in the same way in all sequences, a part of the mismatch that remains in these two is probably due to the reference.

The effect on the height is larger (Fig.~\ref{fig:loops}c, d and Fig.~\ref{fig:map}). Without the height chain, the second pass runs 4.63\,m above or below the first on average over the sequences, and 12.6\,m in sequence 00. With it, the step is 0.03\,m, and the layers of the dense map merge. We measure this step within each trajectory, because the reference is not consistent enough for it: in 02, the two frames of a loop differ in height by 2.06\,m in the reference (median over the loops), but by only 0.01\,m in the stereo measurement. In 05, the chain also recovers the absolute height, to 0.43\,m RMSE from 4.86\,m. This does not hold in general: in 00, the absolute height is still wrong by 5.21\,m RMSE (8.60\,m before), and Fig.~\ref{fig:loops}d shows that the chain flattens the hills, since loops constrain only differences between passes.

\textbf{Map geometry.} We compared the final map of 00 with the scans of the Velodyne HDL-64E in the raw KITTI recording \cite{kitti2013}. The scans were placed on the map trajectory itself, so the comparison shows the errors of the stereo depth and of the fusion, not those of the trajectory. The evaluation covers the 54\,\% of the points that lie in the vertical field of view of the LiDAR and within 30\,m; the upper parts of trees and buildings are above it. Their median distance to the nearest LiDAR point is 0.05\,m, and 86\,\% are closer than 0.2\,m. The median is 0.04\,m on the road surface and 0.09\,m more than 0.5\,m above it. In the other direction, 65\,\% of the LiDAR points 5 to 30\,m ahead of the camera have a map point within 0.1\,m, 83\,\% within 0.2\,m and 93\,\% within 0.5\,m. The distance to the nearest point is only a lower bound of the error: if we move the map sideways by 0.3\,m, the median above the road rises only to 0.15\,m. For comparison, we consider a simpler map that averages the same matches, up to $45\m$, in voxels of 0.2\,m seen at least twice. With both maps thinned to one point per 0.2\,m, 6.3\,\% of its points are more than 0.5\,m from the LiDAR, against 3.9\,\% in ours, while its coverage is slightly higher, with 87\,\% of the LiDAR points within 0.2\,m. Holes remain where the matcher finds no depth, for example on overexposed walls, and some moving vehicles leave traces. Fig.~\ref{fig:dense} shows parts of the dense maps of four drives.

\subsection{Mapping During the Drive}\label{sec:during}
\begin{figure}[t]
\centering
\includegraphics[width=\columnwidth]{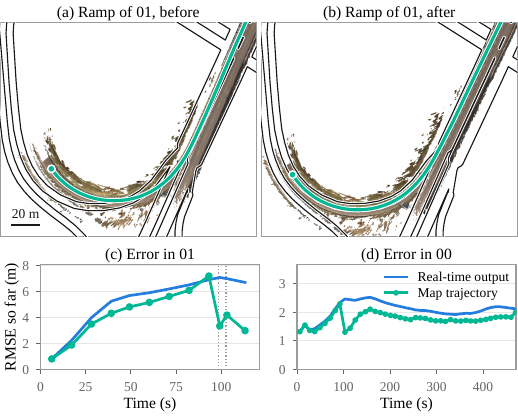}
\caption{Mapping during the drive. (a), (b) Dense map and map trajectory on the ramp of sequence 01, just before and just after the solution that follows the first shape match. Black lines: edges of the OSM roads at the width of our road model. (c), (d) RMSE of all frames so far at every solution, for the map trajectory and for the real-time poses published up to then. Dotted: shape matches.}
\label{fig:live}
\end{figure}

\begin{table}[t]
\centering
\caption{The Mapping Layer During the Drive}
\label{tab:during}
\footnotesize\setlength{\tabcolsep}{4pt}
\begin{tabular}{@{}l r rr rr r@{}}
\toprule
 & & \multicolumn{2}{c}{Time (s)} & \multicolumn{2}{c}{RMSE so far (m)} & \\
\cmidrule(lr){3-4}\cmidrule(lr){5-6}
 & Solutions & Median & Max & Real-time & Map & Dense map (s) \\
\midrule
00 & 44 & 0.27 & 0.85 & 2.07 & \textbf{1.75} & 0.16 \\
01 & 12 & 0.83 & 2.04 & 5.34 & \textbf{4.16} & 0.05 \\
02 & 45 & 0.34 & 1.18 & 1.81 & \textbf{1.52} & 0.24 \\
04 & 3 & 0.02 & 0.02 & 0.82 & \textbf{0.81} & 0.02 \\
05 & 27 & 0.20 & 0.50 & 0.82 & \textbf{0.69} & 0.09 \\
06 & 11 & 0.05 & 0.15 & 0.82 & \textbf{0.67} & 0.05 \\
07 & 10 & 0.04 & 0.08 & 0.73 & \textbf{0.67} & 0.04 \\
08 & 40 & 0.47 & 1.51 & 3.52 & \textbf{2.50} & 0.16 \\
09 & 15 & 0.06 & 0.34 & 1.95 & \textbf{1.53} & 0.08 \\
10 & 12 & 0.05 & 0.25 & 0.94 & \textbf{0.87} & 0.04 \\
\midrule
All & 219 & 0.25 & 2.04 & 1.88 & \textbf{1.52} & 0.09 \\
\bottomrule
\end{tabular}

\vspace{2pt}
\parbox{0.97\columnwidth}{\scriptsize Time: one solution of the batch graph. RMSE so far: horizontal error of all frames up to a solution, for the real-time poses published by then and for the map trajectory, mean over the solutions. Dense map: time from a new solution to the corrected map, mean. Last row: times over all solutions; RMSE and dense map: mean over the sequences.}
\end{table}

Table~\ref{tab:during} shows that the mapping layer improves the trajectory while the vehicle is still driving. At every solution, we compute the RMSE of all frames so far, once for the map trajectory just obtained and once for the real-time poses published up to then. Averaged over the solutions, the map trajectory is more accurate in all ten sequences, with a mean of 1.52 against 1.88\,m. The gain grows with the age of a frame. For the newest 10\,s of the trajectory, the errors of the map trajectory and of the real-time poses are 2.25 and 2.32\,m; for frames older than 80\,s they are 1.03 and 1.55\,m, because most of the roads and loops that correct a frame are reached after it.

Fig.~\ref{fig:live} shows how a correction arrives. On the highway of sequence 01, the errors of both trajectories grow with the distance. The first shape match on the ramp starts a solution, which is available after 2.3\,s. It moves the frames by 7.4\,m on average and by up to 16.3\,m, and the RMSE so far falls from 7.17 to 3.35\,m. The dense map follows within about 0.1\,s and lies on the ramp again. The real-time poses of the highway have already been published and keep their error. A turn has the same effect on the street before it: in sequence 00, the RMSE so far falls from 2.28 to 1.30\,m after about 100\,s.

At the end of the drive, before the images are fused again, the dense map is nearly as good as the final one. On average over the sequences, 95\,\% of its points lie within one voxel (0.1\,m) of the final map. Compared with the LiDAR in sequence 00, the median distance of its points is 0.045\,m, against 0.051\,m for the final map, and 81\,\% of the LiDAR points have a map point within 0.2\,m, against 83\,\%. The coverage is lower because only one pass of a street is shown.

\subsection{Ablation of the Localizer}\label{sec:abl}
\begin{table}[t]
\centering
\caption{Ablation of the Localizer}
\label{tab:ablation}
\footnotesize\setlength{\tabcolsep}{4pt}
\begin{tabular}{@{}l rrr rrr@{}}
\toprule
 & \multicolumn{3}{c}{City} & \multicolumn{3}{c}{Highway} \\
\cmidrule(lr){2-4}\cmidrule(l){5-7}
 & RT & Out & Win & RT & Out & Win \\
\midrule
Full localizer & 1.85 & 0.7 & 1.50 & 6.66 & 0.5 & 7.17 \\
\midrule
$-$ window solve & 3.09 & 2.0 & 4.40 & 6.94 & 5.5 & 10.21 \\
$-$ direction, chord & 2.07 & 1.0 & 1.76 & 10.95 & 10.3 & 8.24 \\
$-$ chord & 1.88 & 0.8 & 1.51 & 6.85 & 0.4 & 6.61 \\
$-$ corridor factors & 2.25 & 1.5 & 2.54 & 6.68 & 0.5 & 6.72 \\
$-$ scale filter & 1.84 & 0.7 & 1.50 & 6.68 & 0.5 & 6.72 \\
$-$ re-localization & 1.84 & 0.7 & 1.53 & 6.86 & 0.6 & 7.21 \\
\midrule
Naive way count & 1.88 & 0.9 & 1.49 & 7.99 & 12.8 & 7.09 \\
\quad and $-$ jump rule & 1.88 & 0.9 & 1.49 & 8.09 & 7.2 & 6.95 \\
Hard corridor in solver & 1.91 & 0.7 & 1.69 & 8.62 & 5.9 & 9.08 \\
\bottomrule
\end{tabular}

\vspace{2pt}
\parbox{0.97\columnwidth}{\scriptsize RT, Win: horizontal RMSE (m) of the real-time output and of the window estimate. Out: frames of the real-time output outside the corridors (\%). City: mean of nine sequences.}
\end{table}

The upper part of Table~\ref{tab:ablation} removes one part at a time; the lower part tests alternatives.

\textbf{City.} Of the map factors, the corridor contributes most: without it, the real-time error rises from 1.85 to 2.25\,m and that of the window estimate from 1.50 to 2.54\,m. The direction and chord factors together account for 0.2\,m. The scale filter makes no difference here, since the improved front-end has almost no scale error. It becomes effective under less favorable conditions: with 1\,\% of scale error added to the front-end, the city error is 2.36\,m with the filter and 2.77\,m without. Its prior $\sigma_0$ has to match the front-end. With the value of the baseline (0.015 instead of 0.005), the real-time error of the improved front-end rises from 2.33 to 2.59\,m over all sequences. The baseline in turn needs the wider prior (2.78 against 2.88\,m).

\textbf{Highway.} Here the order is reversed. Without direction and chord factors, the heading drifts and the error reaches 10.95\,m, more than that of the front-end; corridor factors and scale filter have no effect. The carriageway-aware count of Section~\ref{sec:assoc} matters, too: if every parallel way makes the association ambiguous, the error is 7.99\,m, and 12.8\,\% of the frames are outside.

\textbf{Constraint and solver.} Two variants show why the on-road constraint is kept separate from the estimator, and why both are needed. If the constraint is applied directly to the odometry, without the window solve, the pose stays on a road (2.0\,\% outside in the city), but the city error is 3.09\,m: being on a road is not the same as being localized. On the highway this simple variant is almost as good as the full localizer (6.94 against 6.66\,m), because the along-track error dominates and neither of them observes it. The opposite variant, a hard corridor in the solver (standard deviation 0.05\,m, no kernel, also on ramps), brings nothing in the city and costs 2\,m on the highway (8.62\,m). The assumed width of merging lanes is smaller than the real one, and the solver has to absorb the lateral push that results.

\textbf{Re-localization} has little effect on the real-time pose, since the front-end does not fail on these sequences. It is triggered four times and moves the pose by 8.2 to 13.1\,m.

\subsection{Robustness}\label{sec:robust}
\begin{table}[t]
\centering
\caption{Robustness to Added Disturbances, Horizontal RMSE {\upshape(m)}}
\label{tab:robust}
\footnotesize\setlength{\tabcolsep}{4.2pt}
\begin{tabular}{@{}l rrr rrr@{}}
\toprule
 & \multicolumn{3}{c}{City} & \multicolumn{3}{c}{Highway} \\
\cmidrule(lr){2-4}\cmidrule(l){5-7}
Disturbance & VO & RT & Win & VO & RT & Win \\
\midrule
None & 4.40 & 1.85 & 1.50 & 10.21 & 6.66 & 7.17 \\
\midrule
Start heading $\pm1^\circ$ & 7.03 & 2.14 & 1.60 & 26.25 & 4.85 & 5.23 \\
Start heading $\pm2^\circ$ & 11.83 & 2.38 & 1.75 & 49.67 & 4.74 & 4.63 \\
Start heading $\pm3^\circ$ & 17.00 & 2.69 & 2.19 & 73.69 & 4.67 & 6.61 \\
\midrule
Start position 2\,m & 4.93 & 2.18 & 1.74 & 10.10 & 5.86 & 6.12 \\
Start position 5\,m & 6.75 & 3.22 & 2.71 & 10.53 & 4.02 & 3.99 \\
Start position 10\,m & 10.84 & 4.47 & 4.48 & 12.83 & 7.26 & 7.40 \\
\midrule
Scale $\pm1$\,\% & 5.44 & 2.36 & 1.79 & 16.37 & 12.23 & 10.45 \\
Scale $\pm2$\,\% & 7.75 & 3.36 & 2.51 & 29.00 & 26.36 & 24.40 \\
\midrule
Heading drift $\pm1^\circ$/km & 6.85 & 1.88 & 1.49 & 24.93 & 6.67 & 6.72 \\
Heading drift $\pm2^\circ$/km & 11.53 & 2.01 & 1.51 & 47.24 & 6.84 & 6.95 \\
\midrule
Map offset 1\,m & -- & 1.97 & 1.66 & -- & 6.61 & 7.19 \\
Map offset 2\,m & -- & 2.36 & 2.17 & -- & 6.69 & 6.91 \\
Map offset 3\,m & -- & 3.03 & 2.91 & -- & 5.98 & 6.28 \\
\bottomrule
\end{tabular}

\vspace{2pt}
\parbox{0.97\columnwidth}{\scriptsize VO: front-end with the disturbance. RT, Win: as in Table~\ref{tab:ablation}. $\pm$: mean over both signs. Start position and map offset: mean over three random directions.}
\end{table}

Table~\ref{tab:robust} adds errors to the recorded front-end or to the map and runs the localizer with unchanged parameters. A heading drift of $2\degs$/km, which raises the front-end error in the city from 4.40 to 11.5\,m, costs the real-time pose less than 0.2\,m. Heading is what the map observes best.

The start pose matters more. An error of $1\degs$ or $2\m$ costs 0.3\,m in the city, an error of $5\m$ already 1.4\,m. With an error of $10\m$, the real-time error is 4.47\,m, against 10.84\,m for the front-end with the same start. On average, the localizer removes only a part of such an error.

In the city, an added scale error of 1\,\% costs 0.5\,m, and one of 2\,\% costs 1.5\,m. On the highway, the scale is not observed, and the error rises to 12.2 and 26.4\,m. The along-track scale remains the weak point of the system. An offset of the whole map by $1\m$ costs 0.1\,m in the city, and an offset of $3\m$ costs 1.2\,m: the output cannot be more accurate than the map. On the highway, where the along-track part dominates, the error depends on where the shape match succeeds, and some disturbances even lower it.

\subsection{Runtime}
\begin{table}[t]
\centering
\caption{Processing Time}
\label{tab:runtime}
\footnotesize\setlength{\tabcolsep}{4pt}
\begin{tabular}{@{}l l r@{}}
\toprule
Component & Runs & Time \\
\midrule
Stereo pair to published pose, mean & every frame & 34--41\,ms \\
\quad 95th percentile & every frame & 43--51\,ms \\
\quad of this, localizer & every frame & 1.5--1.9\,ms \\
Loop keyframe & every 5\,m & 43--57\,ms \\
Loop verification & per candidate & 26--43\,ms \\
Dense fusion, stereo pair to map & every 2nd frame & 83--97\,ms \\
Batch graph, all frames so far & about every 10\,s & 0.02--0.92\,s \\
Correction of the dense map & per solution & 0.02--0.24\,s \\
Final dense map (00) & once & 79\,s \\
\bottomrule
\end{tabular}

\vspace{2pt}
\parbox{0.97\columnwidth}{\scriptsize Mean per sequence (95th percentile where stated), as a range over the sequences.}
\end{table}

Table~\ref{tab:runtime} lists the times on an AMD Ryzen Threadripper PRO 5975WX. The front-end, the localizer and the batch graph share six cores, the batch graph in a separate process with low priority; loop closure runs on three further cores and dense mapping on eight. From the stereo pair to the published pose, the system takes 34 to 41\,ms on average, mostly for the front-end and well below the frame period of 100\,ms. All of the 22\,510 poses are published within 82\,ms. A solution interrupts the localizer only while its state is copied, for at most 3\,ms. The dense fusion processes every second pair without skipping any. The time of a solution grows with the length of the drive and with the number of iterations; the longest one takes 2.0\,s. The dense map, with up to 18 million points, is corrected in at most 1.7\,s. The loop keyframes of sequence 00 occupy 59\,MB and the points of its dense map 0.5\,GB.

\subsection{Limitations}
\emph{Scale on straight roads.} On a long straight road, nothing observes the position along the road in real time. The improved front-end reduces this error only moderately: the along-track error on the highway is 6.14\,m, against 7.41\,m with the base front-end. Wheel speed would be a natural remedy.

\emph{Lateral position on the road.} The corridor has no preferred position, so between the road edges the lateral position comes from the odometry alone. Observing road edges or lane markings with the camera could close this gap, up to the accuracy of the OSM centerline.

\emph{Loops and the real-time pose.} Loops are used only for mapping. However, at 78\,\% of the 171 loops, the pose implied by the loop is closer to the reference than the real-time pose (mean error 1.17 against 1.68\,m). Using loops in the localizer is therefore a promising extension for revisited roads.

\emph{Long drives.} Every solution covers the whole drive, and its time grows with the number of frames. For the sequences here, of up to 5.1\,km, it stays far below the interval between two solutions. On much longer drives, the oldest part of the trajectory would have to be condensed.

\emph{Start and height.} The start pose must be given, and larger errors in it are removed only in part (Table~\ref{tab:robust}). Absolute height is not observed.

\section{Conclusion}
We presented \sysname{}, a general framework that aids on-road stereo visual SLAM with OpenStreetMap. Its central idea is that the map constrains only what it knows: the direction of roads, the side on which one drives, and the shape of bends. Three elements follow from this idea. The localizer uses direction, chord and corridor without pulling the vehicle toward a centerline. The on-road constraint acts on the published pose and leaves the estimator free. The mapping layer lets later observations correct the earlier drive, together with the dense map, while the vehicle is still driving. On ten KITTI sequences, the localizer reduced the average horizontal error of visual odometry from 4.99 to 2.33\,m, and 0.7\,\% of the published poses remained outside the driving corridors, down from 36.5\,\%. At the end of the drive, the map trajectory reached 1.45\,m, and loops made revisited places consistent in the plane and in height. Because both layers need only relative poses, the stereo front-end can be exchanged: with each of three front-ends, the localizer more than halved the error in real time, and the map trajectories without loops differ by at most 0.13\,m in RMSE. On ORB-SLAM3, the localizer is about as accurate as the best of the published methods we compare with. The improved front-end lowers the translation error of our SOFT2 implementation from 1.02 to 0.72\,\%.

Three observations may be useful beyond this framework. First, a road boundary is better enforced on the output than inside the estimator, and gradually rather than at once. Second, much of the error on a straight road can be removed once the next bend has been seen. Third, the trust that a map-aided estimator puts in its odometry has to match the quality of that odometry. Future work includes an evaluation on further datasets and with other kinds of odometry, wheel speed for the along-track scale, and road edges from the camera for the lateral position.

\bibliographystyle{IEEEtran}
\bibliography{refs}
\end{document}